\pdfoutput=1
\documentclass[11pt]{article}
\usepackage[letterpaper,margin=1in]{geometry}
\usepackage[T1]{fontenc}
\usepackage{lmodern}
\usepackage{amsmath,amssymb,amsthm}
\usepackage{graphicx}
\usepackage{booktabs}
\usepackage{xcolor}
\usepackage{url}
\usepackage{tikz}
\usetikzlibrary{arrows.meta}
\usepackage{natbib}
\bibpunct{(}{)}{;}{a}{,}{,}
\usepackage{microtype}
\usepackage[font=small,labelfont=bf]{caption}
\definecolor{linkblue}{RGB}{0,60,140}
\usepackage[colorlinks=true,linkcolor=linkblue,citecolor=linkblue,urlcolor=linkblue]{hyperref}
\hypersetup{pdftitle={The Direction of Feedback Can Determine Online Learnability},pdfauthor={Shaoang Li, Jian Li},pdfsubject={Learning theory},pdfkeywords={online learning, experts, temporal feedback}}

\theoremstyle{plain}
\newtheorem{theorem}{Theorem}
\newtheorem{lemma}[theorem]{Lemma}
\newtheorem{proposition}[theorem]{Proposition}
\newtheorem{corollary}[theorem]{Corollary}

\theoremstyle{definition}

\theoremstyle{remark}

\newenvironment{keywords}{\par\medskip\noindent\small\textbf{Keywords:}\ }{\par}

\begin{document}

\begin{center}
{\LARGE\bfseries The Direction of Feedback Can Determine Online Learnability\par}
\vspace{1.2em}
{\large Shaoang Li \qquad Jian Li\par}
\vspace{0.4em}
{Stony Brook University\par}
{\small\texttt{shaoang.li@stonybrook.edu}, \texttt{jian.li.3@stonybrook.edu}\par}
\end{center}
\vspace{0.5em}

\begin{abstract}
We study prediction with expert advice under temporal feedback graphs, in which each decision may use the gains of a prescribed set of other rounds. We show that reversing every observation, while preserving the same pairs of linked rounds, can change whether no-regret learning is possible. We construct acyclic graphs on $n$ rounds with two experts for which one direction forces regret at least $n/24$, while the reverse admits $o(n)$ regret. This separation exposes a limitation of the order-based approach of \mbox{\citet{gs}}. Their upper bound can exceed the minimax regret by an unbounded factor, and their algorithm can incur linear regret on learnable acyclic graphs. We further show that on triangle-free graphs of maximum degree at most $\Delta$, the largest ratio between the regrets of the two directions is $\Theta(\Delta^{1/4})$, even at arbitrarily large prescribed girth. Our proofs characterize regret as the error of simulating a hidden comparator and use a construction that hides a single bit in one direction, while in the other each round can average the gains of rounds that resemble~it.
\end{abstract}

\section{Introduction}
\label{sec:intro}

In prediction with expert advice under temporal feedback graphs \citep{gs}, the decision at each round may use the gains of a prescribed set of other rounds and nothing else. The model covers batched learning, delayed feedback and bounded recall, where a round observes some earlier rounds but not all of them, and it also lets a round observe later ones. A decision keeps no memory beyond its prescribed set, so the identity of the rounds it observes matters as well as their number. We ask whether the \emph{direction} of each observation matters too. Reversing every arrow links the same pairs of rounds, and a sequence of rounds with complete history remains one in reverse order, so any bound that depends only on such sequences takes the same value in both directions.

\begin{figure}[t]
\centering
\begin{tikzpicture}[x=0.84cm,y=0.75cm,>=Stealth,
 every node/.style={font=\small},point/.style={circle,draw=black!75,fill=white,minimum size=5.5mm,inner sep=0pt},
 base/.style={line width=0.7pt,draw=black!85},spoke/.style={line width=0.55pt,draw=blue!55!black}]
\foreach \offset/\orientation in {0/1,8/2}{
\begin{scope}[shift={(\offset,0)}]
\node[point,fill=blue!7] (A) at (0,0) {$a$};
\node[point] (B) at (-2.35,0.50) {$b$};
\node[point] (C) at (-1.42,1.65) {$c$};
\node[point] (D) at (1.42,1.65) {$d$};
\node[point] (E) at (2.35,0.50) {$e$};
\node[point] (F) at (0,-1.20) {$f$};
\ifnum\orientation=1
\foreach \p in {B,C,D,E,F} \draw[spoke,->] (A) -- (\p);
\draw[base,->] (B) -- (C);\draw[base,->] (C) -- (D);
\draw[base,->] (D) -- (E);\draw[base,->] (E) -- (F);\draw[base,->] (B) -- (F);
\node at (0,-1.98) {Forward \quad $R_2=3/2$};
\else
\foreach \p in {B,C,D,E,F} \draw[spoke,<-] (A) -- (\p);
\draw[base,<-] (B) -- (C);\draw[base,<-] (C) -- (D);
\draw[base,<-] (D) -- (E);\draw[base,<-] (E) -- (F);\draw[base,<-] (B) -- (F);
\node at (0,-1.98) {Reversed \quad $R_2=5/4$};
\fi
\end{scope}}
\end{tikzpicture}
\caption{An arrow $j\to i$ means that round $i$ observes round $j$. On the right, $a$ observes the whole outer cycle and can predict its majority. On the left, $a$ must act first. Section~\ref{sec:six} gives matching strategies and adversaries.}
\label{fig:six}
\end{figure}
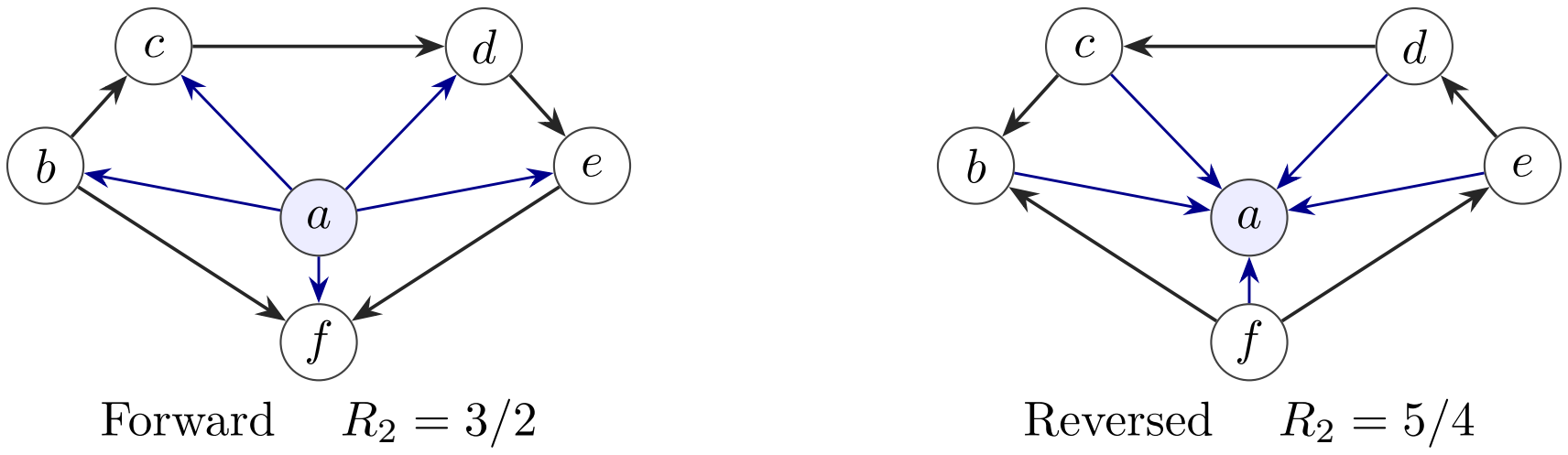

The direction can matter. In the six-round graph of Figure~\ref{fig:six}, where every round after the first observes the first one and at most two of the others, reversal makes the first round act last with all five others in view, and the two-expert minimax regret drops from $3/2$ to $5/4$. Our main result shows that the gap can grow linearly in the number $n$ of rounds: on some graphs the per-round regret vanishes in one direction but stays bounded away from zero in the other. Corollary~\ref{cor:ratio} determines how large the gap can be on triangle-free graphs in terms of the maximum degree, and Corollary~\ref{cor:orders} shows that the known order-based algorithm can fail on learnable graphs.

\paragraph{Model.}
Fix $K\ge2$ experts indexed by $[K]=\{1,\ldots,K\}$. Following \citet{gs}, let $G$ be a known loopless directed graph on $n$ rounds. Write $j\to i$ if round $i$ observes the entire gain vector $g_j\in[0,1]^K$, and let $S_i$ be the in-neighborhood of $i$, the set of rounds that $i$ observes. We call $i$ an observer of $j$, and we also call rounds vertices. Degrees, girth and independent sets refer to the \emph{underlying graph}, the undirected graph that links $i$ and $j$ whenever one observes the other. An oblivious adversary, knowing $G$, fixes the gain array $g=(g_1,\ldots,g_n)$ before play begins. At round $i$, the learner chooses a distribution $p_i(g_{S_i})$ over the $K$ experts using only the observed gains $g_{S_i}=(g_j)_{j\in S_i}$. Thus the gains of a round outside $S_i$ cannot be used at round $i$, even if an earlier decision observed them. The learner may use private randomness independent of the gains. Its expected gain at round $i$ is $\langle p_i(g_{S_i}),g_i\rangle$. Define
\begin{equation}
 R_K(G)=\inf_{(p_i)}\ \sup_g
 \left(\max_{b\in[K]}\sum_{i=1}^n g_{i,b}
       -\sum_{i=1}^n\langle p_i(g_{S_i}),g_i\rangle\right).
 \label{eq:game}
\end{equation}
The usual loss formulation is identical under $g_{i,b}=1-\ell_{i,b}$. Acyclic graphs admit an online implementation in topological order. For cyclic graphs, the model specifies local information constraints without requiring a chronological order of play. Write $G^{\mathrm{rev}}$ for the transpose of $G$, in which every arrow is reversed. For a sequence of graphs we call $R_K(G)=o(n)$ \emph{learnability}.

\paragraph{Reversal can decide learnability.}
Our main theorem gives a gap between linear and sublinear regret, on sparse acyclic graphs without short cycles.

\begin{theorem}[Time reversal]\label{thm:rev}
There is an absolute constant $C_0$ such that for every sufficiently large integer $m$, every integer $\kappa\ge3$ and every integer
\[
 n\ge \exp\!\big(C_0(m^2+\kappa\log m)\big),
\]
there is an acyclic graph $G$ on $n$ rounds of maximum degree at most $5m^2$ and girth greater than $\kappa$ with
\[
 R_2(G)\ge n/24,\qquad R_2(G^{\mathrm{rev}})\le C_0n/\sqrt m.
\]
On the easy direction $G^{\mathrm{rev}}$, a randomized learner attaining this bound uses at most $m-1$ observations per decision.
\end{theorem}

The horizon condition allows $m\asymp\sqrt{\log n}$ and $\kappa\asymp\log n/\log\log n$ simultaneously, with sufficiently small constants. The reverse regret is then $O(n/(\log n)^{1/4})$ at maximum degree $O(\log n)$. No graph of polylogarithmic degree has regret $O(n^{1-c})$ with $c>0$. Indeed, if each round observes at most $d\ge1$ others, then $R_2\ge n/(16\sqrt d)$, so such regret requires a round that observes at least order $n^{2c}$ others (Appendix~\ref{app:degree}). In terms of the maximum degree $\Delta\asymp m^2$, the ratio of the two regrets has order $\Delta^{1/4}$, and Section~\ref{sec:ratio} shows that this order cannot be improved.

\begin{corollary}[Sharp reversal ratio]\label{cor:ratio}
Over graphs whose underlying graph is triangle-free with maximum degree at most $\Delta\ge1$, the supremum of $R_2(G)/R_2(G^{\mathrm{rev}})$ is $\Theta(\Delta^{1/4})$. The lower bound holds for acyclic graphs of arbitrarily large prescribed girth.
\end{corollary}

\paragraph{What a gap requires.}
Counting observations does not determine the rate: for $n$ a power of two, Appendix~\ref{app:rates} gives three acyclic graphs with the same in-degree and the same out-degree at every round, yet two-expert regrets of $\Theta(\sqrt n)$, $\Theta(n^{3/4})$ and $\Theta(n)$, and it determines the rate of random acyclic graphs (Theorem~\ref{thm:public}). Independent sets constrain the regret more directly. If the rounds of an independent set share one fair sign and all other gains are zero, each round of the set acts without information about the sign, so the regret is at least half the size of the set in both directions. Graphs that are learnable in one direction therefore have independence number $o(n)$, and the graphs of Theorem~\ref{thm:rev} have independence number at most $2C_0n/\sqrt m$. On bipartite underlying graphs the independent-set bound is attained: the two-expert regret equals half the independence number in every orientation (Appendix~\ref{app:access}), so a reversal gap requires odd cycles, however long. The adversary of the hard direction is constrained as well. Both adversaries of Figure~\ref{fig:six} leave every round with no information about its own gains: given its view, the two experts are equally likely to win. A law with this property that certifies regret $\rho$ in one direction forces regret at least $2\rho/\pi$ in every orientation (Proposition~\ref{prop:unpred}), so copies of Figure~\ref{fig:six} cannot separate learnability. Under any law that certifies linear regret on a graph with a learnable reversal, the rounds predict their own gains with a total advantage linear in $n$, and the comparator still does better, by~\eqref{eq:stable}. The gap is also limited in size: if one direction is learnable, the two-expert regret in the other is at most $n/10+o(n)$ (Proposition~\ref{prop:limit}).

\paragraph{Proof ideas.}
Section~\ref{sec:certificates} writes $R_K(G)$ as the total error of simulating a hidden comparator from the observed outcomes under the least favorable law (Theorem~\ref{thm:simulate}), and as the best score of a \emph{finite certificate} (Proposition~\ref{prop:exact}). A certificate consists of equally likely hidden states, a comparator in each state and, at each round, a partition of the states into cells that the round cannot tell apart. Section~\ref{sec:six} uses these formulas to verify Figure~\ref{fig:six}. In one round with two equally likely winners, a single cell hides one bit and costs $1/2$.

The hard graph of Theorem~\ref{thm:rev} hides this bit from many rounds at once (Section~\ref{sec:construction}). A state is a site on one of two sides, and the side names the comparator. Each vertex gives every site one of four letters, which with the side fixes its gain there, and pairs up some of the sites. A vertex $v'$ observes a vertex $v$ exactly when the gains of $v$ agree across each pair of $v'$, so $v'$ cannot tell a site from its partner. On the pairs that cross the two sides, which carry one twelfth of the sites, every vertex is blind to the comparator, although its own gain favors it. This forces regret at least $1/24$ per vertex and survives the deletion of any vertices and arrows, so we may stack $m$ copies in batches, each observing only earlier batches, to make the graph acyclic. The other pairs and the unpaired sites add no score and serve the reverse direction.

In reverse, a vertex would like the average gain over a group of rounds that resemble it, but it observes only some members of this group. It draws a latent class for each site given its own letters, samples one visible round in each earlier batch, and runs a full-information experts algorithm on these samples. If every sample had exactly the conditional law of the current round given the latent classes, the current round would be distributed as one more independent sample from its own batch. The gains may differ arbitrarily across batches, and the experts bound, applied to every realization of the samples, would give regret $O(n/\sqrt m)$. Lemma~\ref{lem:basic} shows that sampling among the visible rounds is close to this ideal sampling in $L^2$ operator norm (Section~\ref{sec:coupling} and Appendix~\ref{app:operator}), which controls the error for any single assignment of gains, on average over the observers. Fixing a few sampled observations per vertex in advance then gives the degree and girth bounds (Section~\ref{sec:sparse}).
Section~\ref{sec:consequences} proves the sharp ratio, the limits of order decompositions and the limit on the gap.

\paragraph{Relation to prior bounds.}
Algorithm~1 of \citet{gs} runs a full-information learner on each \emph{order}, a sequence of distinct rounds in which each observes all earlier ones \citep[pp.~6--8]{gs}, and mixes the actions, with regret $O(\mathrm{UB}\sqrt{\log K})$ in terms of the order program $\mathrm{UB}$ \citep[Theorem~3]{gs}. Since $\mathrm{UB}$ depends only on the rounds of orders, it takes the same value in both directions. On \emph{transitive} graphs, where each round observes every round observed by the rounds it observes, every learner has $R_2\ge\mathrm{UB}/50$ \citep[Theorem~15]{gs}, so reversal changes the regret by at most a factor $O(\sqrt{\log K})$. Their proposed lower bound, the independent-set program $\mathrm{ILB}$, gives each independent set a Gaussian signal biased by a common hidden bit, and the gains of a round depend on the total signal of the independent sets containing it. Their Conjecture~12 states that $\mathrm{UB}/\mathrm{ILB}$ is bounded by a constant. Appendix~\ref{app:programs} gives both programs explicitly. The graphs of Theorem~\ref{thm:rev} have $\mathrm{UB}(G^{\mathrm{rev}})=\mathrm{UB}(G)\gtrsim R_2(G)\ge n/24$, while $R_2(G^{\mathrm{rev}})\le C_0n/\sqrt m$, which is $o(n)$ as $m\to\infty$. Thus $\mathrm{UB}$ can exceed the minimax regret by an unbounded factor on acyclic graphs. Section~\ref{sec:orders} proves the stronger claim that the algorithm itself incurs linear regret there. It also explains why the conjecture as stated fails on tournaments with cycles.

\paragraph{Related work.}
Classical expert advice \citep{cl} gives every round full access to the past. Bounded recall \citep{recall} restricts this access to a recent window, and in delayed feedback \citep{qiu} each observation typically remains available once it arrives. Label-efficient prediction \citep{labelEfficient} and non-stationary bandits with constrained feedback \citep{confee} limit the total number of feedback queries available to the learner. Temporal feedback graphs specify which observations each decision may use, allowing us to study the effect of their direction even when the total number of observations is fixed. Under a capacity limit on pending feedback, even equal aggregate delay statistics can give different minimax rates for strongly convex bandit optimization \citep{peak}. Our separation holds with every undirected pair fixed, in a problem where each observation reveals a full gain vector. In feedback graphs over actions \citep{alon,kocak}, playing an action determines which actions' losses are revealed. Here the vertices are rounds, and the graph fixes in advance which rounds each round observes.

Our simulation formula applies the comparison of experiments \citep{blackwell,lecam} to local decisions. In realizable transductive learning, where typically only the target label is hidden, a learner is an orientation of the one-inclusion graph whose out-degrees count its errors, so optimal orientations give optimal learners \citep{asilis}, and \citet{dughmi} analyze its agnostic version for binary classification. There the learner chooses the orientation, whereas here it is part of the problem. Guessing games on directed graphs \citep{riis} also prescribe local views, but there the players aim to maximize the probability that all of them guess correctly at once. Our proof compares Markov kernels on strings with fixed letter counts, known as multi-slices, which carry additional random partitions. Related work on low degree and product distributions on multi-slices appears in \citet{multislice}.

\paragraph{Notation.}
For a family $(X_i)$ write $X_S=(X_i)_{i\in S}$, and let $\mathcal L(X)$ denote the law of $X$. We write $a\lesssim b$ if $a\le Cb$ for an absolute constant $C$, and $a\asymp b$ if both $a\lesssim b$ and $b\lesssim a$. A subscript $K$, as in $\lesssim_K$, allows dependence on $K$. For a function on a probability space we use $\|f\|_{L^1}=\mathbb E|f|$, and for a vector $\|x\|_{\ell^1}=\sum_j|x_j|$. For distributions $P,Q$ on a finite set $\Omega$, their total variation distance is
\[
 \|P-Q\|_{\mathrm{TV}}
 =\frac12\sum_{x\in\Omega}|P(x)-Q(x)|
 =\max_{f:\Omega\to[0,1]}\big(\mathbb E_P[f]-\mathbb E_Q[f]\big).
\]
\section{Simulating the Comparator and Certifying Regret}\label{sec:certificates}

Consider a hidden expert $H$ jointly distributed with finite-valued outcomes $O_1,\ldots,O_n$, one for each round. At round $i$, a randomized rule $q_i$ simulates an expert $\widehat H_i$ from the observed outcomes $O_{S_i}$, and a test that is given the expert together with the current outcome $O_i$ tries to tell whether the expert was simulated. Theorem~\ref{thm:simulate} identifies minimax regret with the total advantage of such tests, under the least favorable law and the best simulator.

\begin{theorem}[Simulation formula]\label{thm:simulate}
For every loopless graph $G$,
\begin{equation}
 R_K(G)=\max_{\mathcal L(O,H)}
 \sum_i\min_{q_i}\left\|\mathcal L(O_i,H)
                    -\mathcal L(O_i,\widehat H_i)\right\|_{\mathrm{TV}} ,
 \label{eq:secret}
\end{equation}
where the maximum is over joint laws of finite-valued outcomes and $H\in[K]$. It suffices to use $O_i\in\{0,1\}^K$. The simulator knows the law but observes only $O_{S_i}$.
\end{theorem}
\begin{proof}
For a fixed law, write total variation as a maximum over tests $f_i(x,b)\in[0,1]$. The objective is affine in each variable on compact polytopes, so the minimax theorem writes the right-hand side of~\eqref{eq:secret} for this law as
\[
 \max_{(f_i)}\min_{(q_i)}
 \mathbb E\sum_i\big(f_i(O_i,H)-f_i(O_i,\widehat H_i)\big).
\]
To compare this with regret, treat $f_i(O_i,\cdot)$ as gains. A simulator can compute all visible gains and run a minimax policy for them. Since the hindsight benchmark dominates $H$, the value is at most $R_K(G)$.

For the reverse inequality we first show that the binary cube suffices. Round each gain independently to a bit of equal mean and run a cube policy on the rounded views. Since $i\notin S_i$, the current rounding is independent of the action. Hence rounding preserves the expected learner reward, and by convexity it can only raise the expected benchmark. On the cube, take a least favorable prior, let $O_i$ be the gains and let $H$ be a best expert in hindsight. By finite minimax, the tests $f_i(x,b)=x_b$ then give at least $R_K(G)$.
\end{proof}

In~\eqref{eq:secret} the simulator knows the law because it solves a dual best-response problem. Even so, by minimax, a bound valid for every law yields a single policy that is good against every adversary (Appendix~\ref{app:access}). Simulation can be easier than recovery. For instance, if $H$ is uniform and independent of all outcomes, then a fresh uniform expert gives distance zero, although the chance of guessing $H$ is only $1/K$.

\paragraph{Finite certificates.}
Draw a state $\omega$ uniformly from a finite multiset. Each state specifies a gain array $g(\omega)$ and a comparator $h(\omega)\in[K]$. At round $i$ choose a partition $\mathcal P_i$ of the states such that the view $g_{S_i}(\omega)$ is constant on each cell. Give round $i$ the score
\begin{equation}
 s_i=\mathbb E\,g_{i,h(\omega)}(\omega)-
 \sum_{\Gamma\in\mathcal P_i}\max_{b\in[K]}
     \mathbb E\big[\mathbf1_{\{\omega\in \Gamma\}}g_{i,b}(\omega)\big].
 \label{eq:score}
\end{equation}
The first term is the expected gain of the comparator. The second is the expected gain of a learner who is told the cell and plays its best action there. Since several cells can share one view, this learner may know more than its view reveals.

\begin{proposition}[Exact value]\label{prop:exact}
For~\eqref{eq:game}, $R_K(G)$ is the maximum of $\sum_i s_i$ over finite certificates with binary gains. The maximum is attained when the cells of each round are the level sets of its view.
\end{proposition}
\begin{proof}
Revealing the cell can only help the learner, so averaging bounds the score from above by regret. Conversely, use an optimal rational prior on the cube, replicate it to uniform weights, and take full view cells with a best comparator in each state. Then conditional best responses attain equality. Appendix~\ref{app:access} proves rationality.
\end{proof}

When $K=2$, identify experts $1$ and $2$ with $+1$ and $-1$, respectively. Put $y_i=g_{i,1}-g_{i,2}$ and $a_i=p_{i,1}-p_{i,2}$. Then doubled regret is
\begin{equation}
 \left|\sum_i y_i\right|-\sum_i a_i y_i,\qquad |a_i|\le1.
 \label{eq:scalar}
\end{equation}
Round $y_i$ independently to a sign $\epsilon_i$ of mean $y_i$, with gains $((1+\epsilon_i)/2,(1-\epsilon_i)/2)$. By the preceding argument this gives the same value. Under a sign law $\nu$, an optimal action takes the sign of the conditional mean, and therefore
\begin{equation}
 2R_2(G)=\max_{\nu}
 \left(\mathbb E_\nu\left|\sum_i\epsilon_i\right|-
 \sum_i\mathbb E_\nu\left|\mathbb E_\nu[\epsilon_i\mid \epsilon_{S_i}]\right|\right).
 \label{eq:bayes}
\end{equation}
For any sign $h$ on the same probability space, $\mathbb E_\nu|\sum_i\epsilon_i|\ge\sum_i\mathbb E_\nu[h\epsilon_i]$, with equality when $h$ is the sign of the sum. With this $h$, the contribution of round $i$ to doubled regret in~\eqref{eq:bayes} is $\mathbb E_\nu[h\epsilon_i]-\mathbb E_\nu|\mathbb E_\nu[\epsilon_i\mid \epsilon_{S_i}]|$. Section~\ref{sec:six} applies these formulas to Figure~\ref{fig:six}, and Section~\ref{sec:construction} hides one common sign from many rounds at once.

\section{Warm-up: A Reversal on Six Rounds}\label{sec:six}

We now compute both values in Figure~\ref{fig:six}. The example shows how the two-expert formulas of Section~\ref{sec:certificates} give matching bounds. Write $a,\ldots,f$ both for the rounds and for their signs, and $\hat a,\ldots,\hat f$ for the mean actions. An upper bound needs a strategy whose doubled regret~\eqref{eq:scalar} is small on every sign array, which suffices by the rounding argument. A lower bound needs a law of signs for which~\eqref{eq:bayes} is large. The views in the two graphs are as follows.
\begin{center}
\begin{tabular}{lcccccc}
\toprule
round & $a$ & $b$ & $c$ & $d$ & $e$ & $f$\\
\midrule
forward view & $\varnothing$ & $a$ & $a,b$ & $a,c$ & $a,d$ & $a,b,e$\\
reversed view & $b,c,d,e,f$ & $c,f$ & $d$ & $e$ & $f$ & $\varnothing$\\
\bottomrule
\end{tabular}
\end{center}

\paragraph{Upper bounds.}
Both strategies are built from copying observed signs. Give some edges $\{i,j\}$ weights $w_{ij}\ge0$ with total at most one at every round, and on each such edge let the endpoint that observes the other add $w_{ij}$ times the other sign to its action. Since $|u+v|=1+uv$ for signs $u,v$, the triangle inequality gives $|\sum_{i\in I}y_i|\le|I|-\sum w_{ij}+\sum w_{ij}y_iy_j$ on the set $I$ of rounds involved, where the last sum is the learner's reward on $I$ (Lemma~\ref{lem:matching} in Appendix~\ref{app:access}). In the forward graph take unit weights on the disjoint edges $bc$, $de$ and $af$, so that $\hat c=b$, $\hat e=d$ and $\hat f=a$. Doubled regret is then at most $6-3$ on every sign array, and $R_2\le3/2$. In the reversed graph $a$ acts last and observes the five other rounds, which form a cycle. Let $S=b+c+d+e+f$, which is odd and hence nonzero, and let $\hat a$ be the sign of $S$. Since $|a+S|=|S|+a\hat a$, the contribution of $a$ cancels. Weight $1/2$ on each edge of the cycle gives $\hat b=(c+f)/2$, $\hat c=d/2$, $\hat d=e/2$ and $\hat e=f/2$, and bounds $|S|$ by $5-5/2$ plus the reward on the cycle. Hence $R_2\le5/4$.

\paragraph{Lower bounds.}
Both adversaries use the same law on the cycle. Let $b,c,d$ be independent fair signs and set $e=b$ and $f=c$, so that $S=2(b+c)+d$. In the forward graph put $a=-bcd$, and in the reversed graph let $a$ be a further independent fair sign. In both graphs every sign has zero mean given its view, so the learner's term in~\eqref{eq:bayes} vanishes. Forward, the views of $c$ and $f$ reveal only $b$ and the product $cd$, the view of $d$ reveals $c$ and $bd$, and the view of $e$ reveals $d$ and $bc$, while $a$ alone says nothing about $b$. In reverse, each of $b,c,d,e$ is independent of the signs it observes, and $a$ is independent of the cycle. When $b=c$ the total $a+S$ has mean absolute value four in both graphs. When $b\ne c$ the total is $a+d$, which equals $2d$ in the forward graph and has mean absolute value one in the reversed graph. Hence $R_2\ge3/2$ forward and $R_2\ge5/4$ in reverse.

The two adversaries differ only in the parity constraint on $a$, and reversal helps the round $a$, which moves from acting blind to observing all other rounds.

\paragraph{A limit of unpredictable adversaries.}
Copies of the example do not separate learnability. Take $n/6$ disjoint copies and let corresponding rounds share their signs. The strategies above, played on each copy, and the adversaries above then give regret exactly $n/4$ forward and $5n/24$ in reverse. The gap is linear in $n$, but so are both regrets. The reason lies in the adversaries. Call a law of signs \emph{unpredictable} on $G$ if every sign has zero mean given its view, as under both laws above. The learner's term in~\eqref{eq:bayes} then vanishes, and the law certifies regret $\frac12\mathbb E_\nu|\sum_i\epsilon_i|$. Regret certified in this way carries over, up to the factor $2/\pi$, to every orientation of the same underlying graph.

\begin{proposition}[Unpredictable signs]\label{prop:unpred}
Let $\nu$ be a law of signs with $\mathbb E_\nu[\epsilon_i\epsilon_j]=0$ whenever $i$ and $j$ are adjacent in the underlying graph of $G$, for instance a law that is unpredictable on $G$. Then every graph $G'$ with the same underlying graph satisfies
\[
 R_2(G')\ge\frac1\pi\,\mathbb E_\nu\Big|\sum_i\epsilon_i\Big| .
\]
\end{proposition}
\begin{proof}
If $i$ observes $j$ in $G$, then $\epsilon_j$ is a function of the view of $i$, so $\mathbb E_\nu[\epsilon_i\epsilon_j]=\mathbb E_\nu\big[\epsilon_j\,\mathbb E_\nu[\epsilon_i\mid\epsilon_{S_i}]\big]$, which is zero for an unpredictable law. In $L^2(\nu)$ the signs are then unit vectors that are orthogonal along the edges. Let $h$ be the sign of $\sum_i\epsilon_i$, with $h=1$ where the sum vanishes. Lemma~\ref{prop:ortho} in Appendix~\ref{app:sep}, applied to $G'$ with $u_i=\epsilon_i$, gives $\pi R_2(G')\ge\sum_i|\mathbb E_\nu[h\epsilon_i]|\ge\mathbb E_\nu|\sum_i\epsilon_i|$.
\end{proof}

Thus an unpredictable law that certifies regret $\rho$ on $G$ forces $R_2(G^{\mathrm{rev}})\ge2\rho/\pi$, and linear regret in one direction gives linear regret in the other. The conclusion is stable. For an arbitrary law $\nu$ of signs on $G$, let $L_\nu=\sum_i\mathbb E_\nu|\mathbb E_\nu[\epsilon_i\mid\epsilon_{S_i}]|$ be the learner's term in~\eqref{eq:bayes} and let $\rho_\nu=\frac12(\mathbb E_\nu|\sum_i\epsilon_i|-L_\nu)$ be the regret that $\nu$ certifies. Appendix~\ref{app:limit} shows that
\begin{equation}
 R_2(G^{\mathrm{rev}})\ge\frac2\pi\,\rho_\nu-\frac12\sqrt{nL_\nu}.
 \label{eq:stable}
\end{equation}
If $\rho_\nu\ge cn$ for a constant $c>0$ while $R_2(G^{\mathrm{rev}})=o(n)$, then $L_\nu\ge(16c^2/\pi^2)\,n-o(n)$. Under any law that certifies linear regret on a graph with a learnable reversal, the rounds therefore predict their own signs with a total advantage linear in $n$, and the comparator still does better by a linear amount. Section~\ref{sec:construction} builds such an adversary, on graphs whose reversal has sublinear regret.

\section{A Graph That Becomes Learnable in Reverse}\label{sec:construction}

\subsection{Hiding One Bit}

Start with one round and two equally likely winners. The comparator knows the winner, and a learner who cannot tell the two states apart wins in only one of them, so the score is $1/2$. We now build a graph on which every vertex faces this situation with probability $1/12$. The rest of the construction adds zero score and makes sampling possible in reverse.

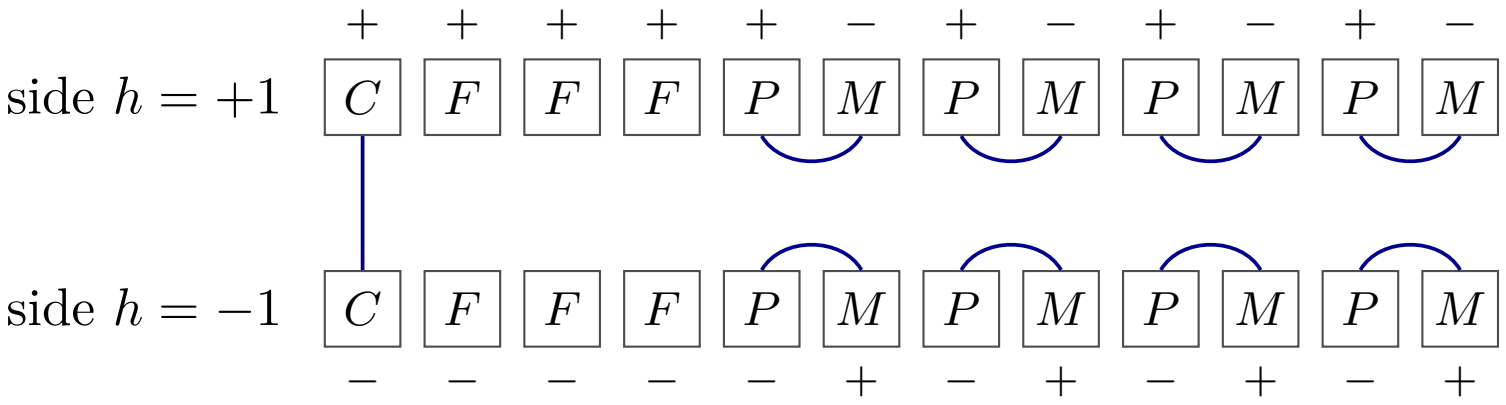
\begin{figure}[t]
\centering
\begin{tikzpicture}[x=0.66cm,y=1cm,
 site/.style={draw=black!70,fill=white,minimum size=5mm,inner sep=0pt,font=\footnotesize},
 pair/.style={line width=0.7pt,draw=blue!55!black}]
\foreach \lab [count=\k from 0] in {C,F,F,F,P,M,P,M,P,M,P,M}{
 \node[site] (u\k) at (\k,1.4) {$\lab$};
 \node[site] (l\k) at (\k,0) {$\lab$};
}
\foreach \k/\su/\sl in {0/+/-,1/+/-,2/+/-,3/+/-,4/+/-,5/-/+,6/+/-,7/-/+,8/+/-,9/-/+,10/+/-,11/-/+}{
 \node[font=\scriptsize] at (\k,1.88) {$\su$};
 \node[font=\scriptsize] at (\k,-0.48) {$\sl$};
}
\draw[pair] (u0) -- (l0);
\foreach \a/\b in {4/5,6/7,8/9,10/11}{
 \draw[pair] (u\a.south) to[bend right=60] (u\b.south);
 \draw[pair] (l\a.north) to[bend left=60] (l\b.north);
}
\node[anchor=east,font=\small] at (-0.6,1.4) {side $h=+1$};
\node[anchor=east,font=\small] at (-0.6,0) {side $h=-1$};
\end{tikzpicture}
\caption{One vertex $v=(X,T)$ with $12$ sites per side for illustration. Boxes show the letters $X_i$, and the adjacent signs give $f_v(i)$. The matching $T$ joins $C$ sites across sides and pairs $P$ with $M$ on each side. The $F$ sites are singletons.}
\label{fig:vertex}
\end{figure}

Take $N$ sites on each side $h=+1,-1$, where $120\mid N$ makes all counts below integers. A hidden site will be drawn uniformly, and its side names the comparator. Use letters $C,F,P,M$ with relative signs $\sigma=(1,1,1,-1)$ and proportions
\[
 \pi=(1,3,4,4)/12.
\]
A vertex $v=(X,T)$ assigns letters $X$ in these proportions on each side. Its matching $T$ pairs the $C$ sites across sides, pairs $P$ with $M$ within each side, and leaves $F$ free. Include every possible assignment and matching. At site $i$ on side $h_i$, the sign of $v$ is $f_v(i)=h_i\sigma(X_i)$. Put an arrow $v\to v'$ exactly when $f_v$ is constant on every pair of $v'$. There is no loop since $f_v$ flips on its own pairs. Figure~\ref{fig:vertex} shows one vertex.

To certify regret, let the adversary draw a uniform site, give every vertex its sign there, and take the side of the site as the comparator. The states are the $2N$ sites. At a vertex $v'$, take the pairs of its matching and its free sites as cells. Every sign that $v'$ observes is constant on these pairs, so $v'$ has the same view at both sites of a pair. It remains to compare the comparator with the best fixed expert in each cell, as in~\eqref{eq:score}. On a cross-side $C$ pair the sign of $v'$ equals the side in both states, so the comparator wins in both states while any fixed expert wins in one. On a same-side $P,M$ pair the comparator and the best expert each win once, and on an $F$ singleton both win. Only the $C$ pairs contribute, and they carry a fraction $1/12$ of the sites, so the regret is at least $(1/12)(1/2)=1/24$ per vertex. We do not optimize this constant.

Deleting vertices or arrows preserves this certificate because every view stays constant on the same cells. Let $\mathcal V$ be the set of all vertices $(X,T)$. Form an acyclic graph $G_{\mathrm{dense}}$ on $n_{\mathrm{dense}}=m|\mathcal V|$ vertices by taking $m$ copies of $\mathcal V$, called batches. Put $(s,v)\to(t,v')$ exactly when $s<t$ and $v\to v'$. Use the same hidden site in all batches.

This adversary is not unpredictable in the sense of Section~\ref{sec:six}. Let $v=(X,T)$ and $v'=(X',T')$ with $v\to v'$. On each pair of $T'$ the sign $f_v$ is constant while $f_{v'}$ takes both values, and at a free site $i$ of $v'$ the product $f_v(i)f_{v'}(i)$ equals $\sigma(X_i)$. Hence, under the uniform hidden site,
\[
 \mathbb E\big[f_vf_{v'}\big]=\frac1{2N}\sum_{i:\,X'_i=F}\sigma(X_i).
\]
The free sites thus carry all the correlation between a vertex and the vertices it observes. This correlation does not vanish on the arrows we keep. On every arrow that the reverse strategy samples, and hence on every arrow of the graph of Theorem~\ref{thm:rev}, the letter counts fixed in Section~\ref{sec:reverse} give $\mathbb E[f_vf_{v'}]=(1/4)(2/3)=1/6$, since a quarter of the sites of $v'$ are free and $\sigma(X_i)$ averages $2/3$ over them. Without the free sites the signs would be uncorrelated along every arrow, and Proposition~\ref{prop:unpred} would give linear regret in every orientation.

\subsection{The Reverse Direction}\label{sec:reverse}

In $G_{\mathrm{dense}}^{\mathrm{rev}}$ a vertex observes later batches of $G_{\mathrm{dense}}$, so we number the batches in reverse order. Then $v=(X,T)$ observes $(Y,T')$ in an earlier batch exactly when $f_v$ is constant on the pairs of $T'$. The reverse learner would like to estimate the mean gain in a group of rounds that resemble the current one, specified by a latent string $U$. Only some members of the group are visible, and the gains may depend on the entire matching. We therefore compare an ideal sampling rule, which draws from the whole group, with a restricted one, which draws only visible vertices. The restricted rule must pair the sites of each sampled vertex so that the observer's own sign is constant on every pair. The two ends of a $C$ pair lie on opposite sides, so their relative signs in $X$ must be opposite. A $P,M$ pair requires equal relative signs.

First consider a single site $i$. We seek a joint law of $X_i,Y_i$ for which the conditional distributions of $f_v(i)$ agree at the two ends of each type of pair, given the respective letters $Y_i$. If $X_i$ and $Y_i$ were independent, the cross-side pairs would force $\sigma(X_i)$ to have mean zero on each side. Since $P$ and $M$ have equal frequencies and only $M$ has negative sign, this would leave no $C$ sites and hence no score.

Introduce a latent class $U_i$ with weights $w_u=\Pr(U_i=u)$. Given $U_i=u$, draw $X_i$ and $Y_i$ independently with common letter probabilities $p_{ux}=\Pr(X_i=x\mid U_i=u)$. Each class mixes one positive letter with $M$ and has mean relative sign $u$. Listing the classes $u=0,1/4,2/3$ from top to bottom and the letters $C,F,P,M$ from left to right, take
\begin{equation}
 p=
 \begin{pmatrix}
 1/2&0&0&1/2\\
 0&0&5/8&3/8\\
 0&5/6&0&1/6
 \end{pmatrix}.
 \label{eq:table}
\end{equation}
The positive letter $y$ of class $u$ has conditional probability $(1+u)/2$, so its marginal $\pi_y$ fixes $w_u=2\pi_y/(1+u)$. This gives $w=(5,16,9)/30$ in the same order. The means $1/4$ and $2/3$ ensure that the weights sum to one and that mixing the three classes at $M$ recovers the mean at $P$. In particular,
\begin{equation}
 \mathbb E[\sigma(X_i)\mid Y_i=C]=0,\qquad
 \mathbb E[\sigma(X_i)\mid Y_i=P]=\mathbb E[\sigma(X_i)\mid Y_i=M]=1/4.
 \label{eq:compat}
\end{equation}
Thus the two ends of each required pair have the same law of $h_i\sigma(X_i)$ given their letters.

Turn the single-site law into exact counts, separately on each side. For instance a triple $(u,x,y)$ occurs $Nw_up_{ux}p_{uy}$ times. A \emph{row} $D=(U,X)$ is an assignment with the required counts of the pairs $(u,x)$, so the rows on each side form a multi-slice. A \emph{column} is a vertex $(Y,T')$, regarded as a candidate to be sampled. The learner draws $U$ uniformly conditional on its own $X$. Define two Markov kernels from rows to columns, which act on functions of the column by averaging.
\begin{itemize}
\item $B$ chooses $Y$ by the prescribed counts with $U$ alone, then a uniform matching. This ideal law depends just on $U$.
\item $A$ chooses $Y$ by the full triple counts with $U,X$, then a uniform matching on whose pairs $f_v$ is constant. Every such column is visible to the current vertex in the reverse graph.
\end{itemize}
All arrangements are uniform subject to the stated constraints. The two identities in~\eqref{eq:compat} ensure that the second matching exists. Since permuting the sites separately on each side acts transitively on rows and on columns, uniform input rows give uniform columns for both kernels. Moreover, conditional on $U$, the actual current vertex under uniform averaging has exactly the ideal law $B$.

\begin{lemma}[Conditional averaging]\label{lem:basic}
With normalized counting measures on the row and column spaces,
\[
 \|A-B\|_{L^2\to L^2}=O(N^{-1/2}).
\]
\end{lemma}

The two laws can differ greatly at a single row, so the estimate is a statement about averages: for \emph{any fixed assignment of gains to columns}, the error is small on average over rows. This is what regret needs, since it sums the error over all vertices against one gain array. Section~\ref{sec:coupling} sketches the proof of Lemma~\ref{lem:basic}, and Appendix~\ref{app:operator} gives the details.

\subsection{The Reverse Strategy}

Draw $U$ as above, then independently sample one column from $A$ in each earlier batch and observe its gain vector. Feed these gain vectors in order to exponential weights with learning rate $\lambda$ and use its next action, afresh at every decision.

For the ideal version, which samples from $B$, draw one $U$ and, given $U$, independently sample one $B$ column in every batch, with gain vectors $x_1,\ldots,x_m$. Conditional on $U$ the current vertex of batch $t$ also has law $B$, so at a uniform vertex of batch $t$ the ideal decision earns $\mathbb E\langle p_t,x_t\rangle$, where $p_t$ is the exponential-weights action after $x_1,\ldots,x_{t-1}$. The experts bound \citep{cl}, applied to every realization, gives
\[
 \sum_{t=1}^m\mathbb E\langle p_t,x_t\rangle
 \ge\mathbb E\max_b\sum_{s=1}^m x_{s,b}-\frac{\log K}{\lambda}-\frac{m\lambda}8
 \ge\max_b\sum_{s=1}^m\bar g_{s,b}-\frac{\log K}{\lambda}-\frac{m\lambda}8 ,
\]
where $\bar g_s$ is the average gain vector of batch $s$. The last step holds because each $x_s$ is a uniform column of batch $s$ and an expected maximum is at least the maximum of the expectations.

Fix a gain array $g$. For batch $s$, let $\delta_s(g)$ be the total variation distance between the conditional laws of the sampled gain vector under $A$ and $B$, averaged over rows. Given the row, use an optimal coupling of the two gain vectors in each earlier batch, independently across batches. A uniform vertex in batch $t$ and its draw of $U$ give a uniform row. Thus the coupled gains from batch $s<t$ differ with probability $\delta_s(g)$. Replacing one sampled gain vector $x$ by $x'$ changes the current reward by at most $\min\{1,\lambda/2\}$. Indeed, along the segment from $x$ to $x'$ the derivative of the reward is $\lambda$ times the covariance, under the exponential weights, of the current gain and $x'-x$, two vectors whose ranges over the experts are at most $1$ and $2$. Replacing the $t-1$ samples one at a time therefore costs at most $\min\{1,\lambda/2\}\sum_{s<t}\delta_s(g)$ in expected reward per decision, averaged over batch $t$.

For a minimax bound, choose $\delta$ so that $\delta_s(g)\le\delta$ for every batch $s$ and every gain array $g$ over the chosen alphabet. The binary cube $\{0,1\}^K$ suffices, since independent rounding of the visible gains extends the guarantee to continuous gains with the same observations (Section~\ref{sec:certificates}). Averaging over $t$ gives
\begin{equation}
 \frac{R_K(G_{\mathrm{dense}}^{\mathrm{rev}})}{n_{\mathrm{dense}}}
 \le \frac{\log K}{m\lambda}+\frac{\lambda}{8}
     +\frac{m-1}{2}\,\min\{1,\lambda/2\}\,\delta .
 \label{eq:sample}
\end{equation}
For two experts we may instead round the gain differences to signs. If $f$ is the sign function of batch $s$, the sampled signs have conditional means $Af$ and $Bf$, so $\delta_s(g)=\|(A-B)f\|_{L^1}/2\le\|A-B\|_{L^2\to L^2}/2$. Thus $\delta=\|A-B\|_{L^2\to L^2}/2$ works for all sign arrays. Take $\lambda=\sqrt{8\log 2/m}$. For $G_{\mathrm{dense}}^{\mathrm{rev}}$, $N\asymp m^2$ already suffices, because Lemma~\ref{lem:basic} then makes all three terms $O(1/\sqrt m)$. Appendix~\ref{app:sample} bounds $\delta$ for $K$ experts.

\section{Conditional Averaging and the Proof of Theorem~\ref{thm:rev}}\label{sec:simulation}

\subsection{Why the Two Kernels Are Close}\label{sec:coupling}

We sketch the proof of Lemma~\ref{lem:basic}, which Appendix~\ref{app:operator} gives in full. It rests on three facts. First, the ideal kernel is an exact average of the visible one. Let $\Pi$ be the conditional expectation given $U$ on functions of the row. Then $B=\Pi A$, because the permutations of sites fixing $U$ act transitively on the columns that $B$ can produce from $U$, as the letters $C$ and $P$ each occur in a single class of~\eqref{eq:table}. With uniform measures on rows and columns it therefore suffices to bound the largest eigenvalue $\xi$ of
\[
 W=(A-B)(A-B)^*=(I-\Pi)\,AA^*(I-\Pi) .
\]
Second, the Markov kernel $AA^*$ on rows, which samples a column by $A$ and then a new row given this column, acts almost independently on a few sites. At a site of input class $u$ its output has a fixed law $Q_u$, up to $O(k/N)$ in total variation given the output at $k$ other sites, and two independent outputs agree with probability bounded below. Third, an eigenfunction $f$ with $\xi>0$ satisfies $\Pi f=0$, and after taking differences of translates under swaps of sites we may assume that it changes sign under $t\ge1$ disjoint swaps and vanishes when the two entries of a swapped pair agree. Replacing the swapped pairs of the output one at a time by independent draws from the laws $Q_u$ changes $AA^*f$ by $O(\|f\|_\infty/N)$ in total, since the $j$th replacement matters only when the first $j-1$ independent pairs all disagree. The independent draws depend on the input only through $U$, so $I-\Pi$ removes them, and $\|A-B\|_{L^2\to L^2}^2=\xi=O(1/N)$.

\subsection{Sparsifying the Graph}\label{sec:sparse}

Take $N=120\lceil m^2/120\rceil$. Then Lemma~\ref{lem:basic} and~\eqref{eq:sample} give normalized regret $O(1/\sqrt m)$ on $G_{\mathrm{dense}}^{\mathrm{rev}}$, which has very large degree and many short cycles. For each letter string sample the same number of independent uniform matchings, as many as the horizon allows. Let $V_0$ be the total number of entries in the resulting list, counting repetitions. Use this list in every batch. A second-moment estimate for $W$ preserves the bound of Lemma~\ref{lem:basic} on the list (Appendix~\ref{app:size}). With $Z=\exp(O(m^2))$ possible rows, a sampled column is then any given vertex with probability at most $2Z/V_0$. Each vertex samples $m$ \emph{plans}, independent runs of the sampling step of the reverse strategy, each requesting one vertex per earlier batch. The plans are independent, so Hoeffding's inequality controls all sign arrays simultaneously.

In the spirit of the deletion method \citep{erdos}, reveal the requests one at a time, and accept a request exactly when its target has fewer than $4m^2$ accepted requests so far and lies at distance at least $\kappa$ from the requesting vertex in the graph of the requests accepted so far. This graph then has degree at most $5m^2$ and girth greater than $\kappa$ by construction. A request fails the first test with probability $e^{-\Omega(m^2)}$, by a Chernoff bound. It fails the second only if its target falls in a ball of at most $(5m^2)^\kappa$ vertices that the earlier requests determine, which has probability at most $2Z(5m^2)^\kappa/V_0$. The size hypothesis gives $V_0\ge m^3Z(5m^2)^\kappa$, so the plans with a rejected request are an expected fraction at most $me^{-\Omega(m^2)}+2/m^2$ of all plans, and we discard them.

We can thus fix plans meeting the payoff bound with at most an $m^{-1/2}$ fraction discarded (Appendix~\ref{app:plans}). Choose a plan uniformly at each decision, replacing discarded plans by uniform play, so that each decision uses at most $m-1$ observations. Isolate the vertices outside the lists, at most a $1/m$ fraction. In the hard direction all deletions preserve the certificate, and the isolated vertices receive the hidden side sign, so the lower bound $n/24$ persists. Appendix~\ref{app:sparse} gives the details and completes the proof of Theorem~\ref{thm:rev}.

\section{The Sharp Ratio, Orders and a Limit on the Gap}\label{sec:consequences}

\subsection{The Sharp Reversal Ratio}\label{sec:ratio}

Both regrets are at most $n/2$, so a lower bound on $R_2$ that holds in every orientation bounds the reversal ratio from above. Gaussian signs give one. If unit vectors $u_i$ are orthogonal along the edges of the underlying graph, that is, form an orthonormal representation of its complement \citep{lovasz}, then $R_2\ge\pi^{-1}\sum_i|\langle u_i,h\rangle|$ for every unit vector $h$, in every orientation (Lemma~\ref{prop:ortho} in Appendix~\ref{app:sep}). On a triangle-free underlying graph with degrees $d_i$ and average degree $\bar d$, put $\theta=(1+\bar d)^{-1/2}$ and take orthonormal $e_0,e_1,\ldots,e_n$. Normalize the vectors
\[
 v_i=\sqrt{2\theta}\,e_0+e_i-\theta\sum_{j\sim i} e_j .
\]
Adjacent vertices have no common neighbor, so their inner product is $2\theta-2\theta=0$. Here $\|v_i\|^2=1+2\theta+\theta^2d_i$ and $\theta^2\bar d\le1$, and $x\mapsto x^{-1/2}$ is convex, so taking $h=e_0$ and applying Jensen's inequality gives
\[
 R_2\ge\frac{\sqrt{2\theta}}{\pi}\sum_i\frac1{\|v_i\|}
 \ge\frac{n\sqrt{2\theta}}{\pi\sqrt{1+2\theta+\theta^2\bar d}}
 \ge\frac{n}{\sqrt2\,\pi\,(1+\bar d)^{1/4}} .
\]
Hence the ratio is $O((1+\bar d)^{1/4})=O(\Delta^{1/4})$. Theorem~\ref{thm:rev} with $m=\lfloor\sqrt{\Delta/5}\rfloor$ matches this order for large $\Delta$, which proves Corollary~\ref{cor:ratio}, also when $\Delta$ bounds only the average degree. The same order holds for every fixed $K$ (Appendix~\ref{app:inspect}). Without the triangle-free condition the ratio is still $O(\sqrt\Delta)$ (Appendix~\ref{app:degree}). At fixed $n$, the minimum triangle-free regret is $\Theta(n^{5/6})$ (Appendix~\ref{app:triangle}).

\subsection{Limits of Order Decompositions}\label{sec:orders}

An order-local strategy uses only the preceding rounds in a single order containing the current round. Mixing weights may depend on the graph and the round. The order program $\mathrm{UB}$ of \citet[Equation~(3)]{gs} bounds the regret of their Algorithm~1, with each Hedge instance tuned as in their Lemma~1, from above up to a factor $O(\sqrt{\log K})$. Its value depends only on the vertex sets of maximal orders (Appendix~\ref{app:programs}).

\begin{corollary}[Limits of orders]\label{cor:orders}
There are acyclic graphs with $R_2=o(n)$ on which the order program has value at least $n/\sqrt2$ and every gain-independent mixture of order-local strategies incurs worst-case regret at least $n/8$. In particular Algorithm~1 of \citet{gs} can incur linear regret on learnable graphs, and no quantity that bounds $R_2$ from below can match the order program up to a constant factor on all acyclic graphs.
\end{corollary}
\begin{proof}
In the easy direction of Theorem~\ref{thm:rev}, triangle-freeness limits each order to two vertices. The order program is then at least $n/\sqrt2$ by Cauchy--Schwarz (Appendix~\ref{app:sep}), while every lower bound on $R_2$ is at most $C_0n/\sqrt m$. An order-local strategy observes at most one other sign. Draw a fair sign $H$ and conditionally independent signs of mean $H/2$. From at most one sign the error in guessing $H$ is at least $1/4$, which costs at least $1/8$ per round against action $H$. Fixed mixtures inherit the bound, and the hindsight benchmark is at least as good as $H$.
\end{proof}

Refuting Conjecture~12 of \citet{gs} as stated takes one more step. In \citet[Equation~(12)]{gs}, a vertex observed by nobody has an unconstrained singleton weight, so $\mathrm{ILB}$ is unbounded on every nonempty acyclic graph. For the program as stated, Appendix~\ref{app:programs} constructs tournaments on $N$ vertices with $\mathrm{UB}=\Omega(N/\sqrt{\log N})$ and $\mathrm{ILB}\le\sqrt{3N}$. Thus $\mathrm{UB}/\mathrm{ILB}=\Omega(\sqrt{N/\log N})$, and the conjecture fails on general temporal feedback graphs.

The gap between order-local strategies and optimal play can also be polynomial in $n$. Appendix~\ref{app:triangle} gives acyclic triangle-free graphs with $R_2=O(n^{5/6})$ on which every such mixture still has regret at least $n/8$.

\subsection{A Limit on the Gap}\label{sec:limit}

\begin{proposition}[Limit on the gap]\label{prop:limit}
For every loopless graph $G$ on $n$ rounds and every real $\gamma>1$,
\[
 \frac{R_2(G)}{n}\le\frac1{10}+\frac{2}{5(5\gamma^2-4)}
 +\frac{4\pi\gamma(\gamma^2-1)}{5\gamma^2-4}\,\frac{R_2(G^{\mathrm{rev}})}{n}.
\]
In particular, if $R_2(G_n^{\mathrm{rev}})=o(n)$ along a sequence of graphs, then $\limsup_n R_2(G_n)/n\le1/10$.
\end{proposition}

The proof (Appendix~\ref{app:limit}) turns an optimal law in~\eqref{eq:bayes} for $G$ into a Gaussian adversary for $G^{\mathrm{rev}}$. Every sign that a round observes is a function of its view, hence orthogonal to every function with zero conditional mean given this view. After reversal, everything a round observes is therefore independent of one Gaussian direction attached to it, and the adversary's sign there keeps a component in this direction while staying correlated with a common comparator. When the law is unpredictable the signs themselves give these directions, which is Proposition~\ref{prop:unpred}, and the same comparison proves~\eqref{eq:stable}. A maximal matching alone gives the constant $1/4$ (Appendix~\ref{app:access}).

\bibliographystyle{plainnat}
\bibliography{references}

\clearpage
\appendix
\section{Minimax and Finite Certificates}\label{app:access}

\paragraph{One prior for all rounds.}
A state $\omega$ specifies an array of binary gains. Write $o_i(\omega)$ for its restriction to $S_i$ and $C(\omega)=\max_b\sum_i g_{i,b}(\omega)$. Let $\Omega$ contain all such states. The rounding argument in Theorem~\ref{thm:simulate} identifies the value of this finite game with that of the continuous game. Apply the finite minimax theorem to a distribution $\nu$ over states against deterministic decision tables. A mixture of tables earns the same expected reward as its mean actions, and under fixed $\nu$ each entry of a table can be optimized separately, so
\begin{equation}
 R_K(G)=\max_\nu\Big(\sum_{\omega\in\Omega}\nu_\omega C(\omega)-
 \sum_{i,z}\max_b\sum_{\omega:o_i(\omega)=z}
          \nu_\omega g_{i,b}(\omega)\Big).
 \label{eq:dual}
\end{equation}
With a variable for each inner maximum, constrained to dominate every corresponding action sum, this is a linear program with rational coefficients and a finite optimum. It therefore has a rational optimal solution. Replication gives a uniform multiset of states. Take a maximizing comparator in each state and full view cells. The total score then equals the value of~\eqref{eq:dual}, which proves Proposition~\ref{prop:exact}.

\paragraph{Matchings.}
The simplest strategies for two experts let a round copy a sign that it observes. The following bound gives the forward strategy of Section~\ref{sec:six}, and its proof, applied to the outer cycle, gives the copying part of the reversed one.

\begin{lemma}[Fractional matchings]\label{lem:matching}
Give every edge $e$ of the underlying undirected graph a weight $w_e\ge0$ so that the weights at each vertex sum to at most one. Then $2R_2(G)\le n-\sum_e w_e$.
\end{lemma}
\begin{proof}
Write $\mu_i\le1$ for the total weight at $i$. On each edge $e=\{i,j\}$ name the endpoints so that $i$ observes $j$, and let $i$ add $w_ey_j$ to its action. The actions lie in $[-1,1]$ and earn $\sum_e w_ey_iy_j$ in~\eqref{eq:scalar}. Doubled regret is then convex in each $y_i$, so it suffices to consider signs. For signs $|y_i+y_j|=1+y_iy_j$, and the triangle inequality gives
\[
 \Big|\sum_i y_i\Big|\le\sum_{e=\{i,j\}}w_e|y_i+y_j|+\sum_i(1-\mu_i)
 = n-\sum_e w_e+\sum_{e=\{i,j\}}w_ey_iy_j .
\]
\end{proof}

A maximal matching with $k$ edges leaves $n-2k$ vertices uncovered, and these are independent. A common hidden sign on an independent set forces regret half its size in both directions, so $n-2k\le2R_2(G^{\mathrm{rev}})$, and the lemma with unit weights on the matching gives
\[
 R_2(G)\le\frac n4+\frac{R_2(G^{\mathrm{rev}})}2 .
\]
Proposition~\ref{prop:limit} improves the leading constant $1/4$ to $1/10$.

\paragraph{Bipartite graphs.}
With two experts on a bipartite underlying graph, $R_2=\alpha/2$ for the independence number $\alpha$, in every orientation. Indeed a common hidden sign on an independent set gives the lower bound, with zero gains elsewhere. For the upper bound, Lemma~\ref{lem:matching} with unit weights on a maximum matching of size $k$ gives $2R_2\le n-k$, and $n-k=\alpha$ in a bipartite graph by K\H{o}nig's theorem. Thus the reversal gap on high-girth graphs requires odd cycles, however long.

\section{Proof of the Conditional Averaging Lemma}\label{app:operator}

This appendix proves Lemma~\ref{lem:basic}. Appendix~\ref{app:arrays} recalls the two kernels and shows that $B$ is exactly the average of $A$ over the letters of the row given its classes, which reduces the lemma to the single Markov kernel $AA^*$ on rows. Appendix~\ref{app:couple} shows that this kernel acts almost independently at a few sites, and Appendix~\ref{app:stopped} concludes. All constants below are absolute, since the table~\eqref{eq:table} is fixed. As in Section~\ref{sec:construction}, the \emph{cells} of a column $(Y,T')$ are the pairs of its matching $T'$ and its $F$ sites.

\subsection{Rows, Columns and a Projection Identity}\label{app:arrays}

There are two sides $h=\pm1$, each with $N$ distinguishable sites, where $120\mid N$. Order the classes $u$ as in~\eqref{eq:table}, with weights $w=(5,16,9)/30$ and letter laws $p_{u,\cdot}$, so that $\pi_y=\sum_uw_up_{uy}$. A row $D=(U,X)$ has exactly $Nw_up_{ux}$ sites with $(U,X)=(u,x)$ on each side. Thus the rows on one side are the strings of one type over the alphabet of pairs $(u,x)$, a multi-slice in the terminology of \citet{multislice}. A column $(Y,T')$ has $N\pi_y$ sites of letter $y$ on each side. Its cells form five families: the cross pairs, which join two $C$ sites on opposite sides, the same-side pairs of a $P$ site and an $M$ site on each of the two sides, and the single $F$ sites on each of the two sides. A family of pairs has two \emph{ends}, namely the $C$ sites of the two sides for the cross pairs, and the $P$ sites and the $M$ sites of the side for the same-side pairs. A family of single sites is its own end. Thus the sites of a given side and letter form one end of one family. All arrays in the proof have prescribed counts on each side, and every count below is an integer because $120\mid N$.

As in Section~\ref{sec:construction}, the sign of a row $(U,X)$ at site $i$ on side $h_i$ is $f_X(i)=h_i\sigma(X_i)$. The following draws define kernels from rows to columns.
\begin{itemize}
\item $B$ draws $Y$ uniformly with exactly $Nw_up_{uy}$ sites with $(U,Y)=(u,y)$ on each side, and then draws a uniform matching.
\item $A$ draws $Y$ uniformly with
\begin{equation}
 \#\{(U,X,Y)=(u,x,y)\text{ on side }h\}
       = Nw_u p_{ux}p_{uy} .
 \label{eq:triple}
\end{equation}
It then draws a matching uniformly subject to $f_X$ being constant on each pair.
\end{itemize}
Under~\eqref{eq:triple} the sites of letter $y$ on a side carry the pair $(u,x)$ in the proportions
\begin{equation}
 \beta_y(u,x)=\frac{w_up_{uy}p_{ux}}{\pi_y}.
 \label{eq:beta}
\end{equation}
By~\eqref{eq:compat}, each value of $f_X$ then has frequency $1/2$ among the $C$ sites of either side, and on each side the $P$ sites and the $M$ sites carry the two values of $f_X$ in the same proportions. Hence the two ends of each family of pairs carry each value of $f_X$ equally often, and the matching required by $A$ exists. For both kernels the number of choices at each step depends only on the prescribed counts, so each kernel gives equal weight to all the columns that it can produce from a given row. Every set of sites used below consists of the sites of one side with a given pair $(U,X)$ or a given letter of the column, and has size at least $\rho N$ for an absolute $\rho>0$.

\paragraph{Symmetry and the current vertex.}
Give both spaces uniform probability measures. Within-side permutations act transitively on each space. Indeed rows have fixed counts on each side, and for two columns one can map the cells of each family in the first onto the cells of that family in the second, end to end. These permutations commute with both kernels, and hence with the adjoints, since both measures are invariant. In particular both column marginals are uniform. To generate a row from the \emph{current} vertex $(X,T_0)$, draw $U$ uniformly among the class strings with exactly $Nw_up_{ux}$ sites with $(U,X)=(u,x)$ on each side. For a uniform current vertex this gives the uniform row law. Conditional on $U$, the current vertex has law $B$, since the table of $(U,X)$ is prescribed and $T_0$ remains uniform. This claim conditions only on $U$. No realized gain enters the draw.

\paragraph{The ideal kernel is a conditional average.}
For a function $f$ of the row let $\Pi f=\mathbb E[f\mid U]$ under the uniform row law, so that $(\Pi f)(U,X)$ averages $f(U,\widetilde X)$ over the letter strings $\widetilde X$ that form a row with $U$. This is the orthogonal projection of the $L^2$ space of the rows onto the functions of $U$. We claim that
\begin{equation}
 B=\Pi A,\qquad\text{and hence}\qquad
 W=(A-B)(A-B)^*=(I-\Pi)\,AA^*(I-\Pi).
 \label{eq:ideal}
\end{equation}
Fix $U$, draw $\widetilde X$ uniformly as above, and draw a column from $A$ at the row $(U,\widetilde X)$. Every row has the same number of columns under $A$, so the triple $(\widetilde X,Y,T')$ is uniform on a set that is preserved by the within-side permutations fixing $U$. The law of the column $(Y,T')$ is therefore invariant under these permutations. Summing~\eqref{eq:triple} over $x$ gives the counts of $B$, so this law is carried by the columns that $B$ can produce from $U$, on which $B$ is uniform. An invariant law on a single orbit is uniform, so it remains to show that the permutations fixing $U$ act transitively on these columns. Take two of them. Their letters have the same counts of the pairs $(u,y)$ on each side, so a permutation fixing $U$ maps one letter string to the other, and we may assume that the two columns have the same letters $Y$. In~\eqref{eq:table} the letter $C$ occurs only in the first class and the letter $P$ only in the second. Hence a permutation that moves only $C$ sites within one side, or only $P$ sites within one side, fixes both $U$ and $Y$. Permuting the $C$ sites of one side maps the cross pairs of the first column onto those of the second. Permuting the $P$ sites of each side, with every $M$ site fixed, does the same for the same-side pairs. This proves $B=\Pi A$. Since $\Pi$ is self-adjoint, $A-B=(I-\Pi)A$ and $(A-B)^*=A^*(I-\Pi)$, which gives the formula for $W$.

\subsection{The One-Site Estimate}\label{app:couple}

An adjoint with these probability measures samples a row from the conditional law of the input given the column. The kernel $A$ gives equal weight to all its compatible pairs of a row and a column, so $A^*$ draws the row uniformly subject to the counts~\eqref{eq:triple} and to its sign being constant on each pair of the column. Thus $AA^*$ is a Markov kernel on rows. From an input row $D=(U,X)$ it draws a column $(Y,T')$ by $A$ and then an output row $D'=(U',X')$ by $A^*$, and both $(U,X,Y)$ and $(U',X',Y)$ have the counts~\eqref{eq:triple}. For a class $u$ put
\[
 Q_u(u',x')=\sum_y p_{uy}\,\beta_y(u',x') .
\]
Here the forward letter has law $p_{u,\cdot}$, and $\beta_y$ in~\eqref{eq:beta} is the backward law given letter $y$. Fix the input row $D$, a set $E$ of $k$ sites and a site $i\notin E$. We claim that, uniformly over the attainable outputs $D'_E$ on $E$,
\begin{equation}
 \big\|\mathcal L(D'_i\mid D,D'_E)-Q_{U_i}\big\|_{\mathrm{TV}}\le \frac{4k}{\rho N} .
 \label{eq:onesite}
\end{equation}
Condition on $D$ and $D'_E$ throughout. The \emph{stratum} of $i$ consists of the sites that share its side and its pair $(U,X)$. Draw a site $s$ uniformly from the stratum and then a site $s'$ uniformly among the sites on the side of $s$ that carry the letter $Y_s$, using independent randomness. For every column and every output row, $Y_s$ has law $p_{U_i,\cdot}$ and, given $s$, the output $D'_{s'}$ has law $\beta_{Y_s}$, by the counts~\eqref{eq:triple} of the input and of the output. Hence $D'_{s'}$ has law exactly $Q_{U_i}$, and it remains to compare $D'_i$ with $D'_s$ and $D'_s$ with $D'_{s'}$.

\paragraph{Resampling the site.}
A within-side permutation that moves only sites of the stratum fixes $D$. It commutes with $A$ and with $A^*$ (Appendix~\ref{app:arrays}), so it preserves the joint law of the column and the output given $D$. If it also fixes $E$ pointwise, it preserves this joint law given $D$ and $D'_E$. Exchanging $i$ with a site $j$ of the stratum outside $E$ therefore shows that $D'_j$ has the conditional law of $D'_i$. Hence the laws of $D'_i$ and $D'_s$ differ by at most $\Pr(s\in E)\le k/(\rho N)$ in total variation.

\paragraph{Resampling within the letter.}
Call a cell of the column \emph{touched} if it contains a site of $E$. At most $2k$ sites lie in touched cells, so $s$ lies in one with probability at most $2k/(\rho N)$. Suppose that it does not, and condition in addition on the column. Given the column the output no longer depends on $D$, and its law is invariant under every permutation that maps the cells of one family to one another, end to end, and fixes all other sites. Such a permutation of untouched cells fixes $E$ pointwise. Hence, given the column and $D'_E$, the outputs at the sites of untouched cells at the end of $s$ all have the same law. The two sites of a cross pair move together, so this covers the cross pairs, whose sites lie on different sides. The end of $s$ consists of the sites with the side and the letter of $s$, among which $s'$ is uniform, and a touched cell contains at most one of them. Thus $s'$ lies in a touched cell with probability at most $k/(\rho N)$, and otherwise $D'_{s'}$ has the conditional law of $D'_s$. The laws of $D'_s$ and $D'_{s'}$ therefore differ by at most $3k/(\rho N)$, which proves~\eqref{eq:onesite}.

\paragraph{Agreement.}
With $E$ empty,~\eqref{eq:onesite} says that the output at a site of input class $u$ has law $Q_u$. The letter $M$ has positive probability in every class, so $Q_u(u',x')\ge p_{uM}\beta_M(u',x')>0$ for every output value $(u',x')$ with $p_{u'x'}>0$. By finiteness there is an absolute $c>0$ such that two independent outputs with laws $Q_u$ and $Q_{\tilde u}$ agree with probability at least $c$, for all classes $u,\tilde u$.

\subsection{Antisymmetric Eigenfunctions}\label{app:stopped}

By~\eqref{eq:ideal} it suffices to bound the largest eigenvalue of $W=(I-\Pi)AA^*(I-\Pi)$, which commutes with within-side permutations because $A$, $A^*$ and $\Pi$ do.

\paragraph{Choosing the pairs.}
Fix a nonzero eigenfunction of $W$ with eigenvalue $\xi>0$. If swapping two unused sites on one side changes the function, mark the pair and replace the function by its difference with its translate under that swap. The difference is nonzero, has the same eigenvalue and changes sign under that swap. Disjoint swaps commute, so earlier sign changes persist. Continue until no such swap remains.

Call the final function $f$ and the number of pairs $t$. Any two rows agreeing on the marked sites are related by within-side permutations of unused sites, since the remaining counts agree. Thus $f=\bar f(\text{marked entries})$ for a function $\bar f$ of the marked entries alone. Extend $\bar f$ by zero to infeasible words. Whenever two entries of a marked pair agree, the swap fixes the word and $\bar f$ vanishes. Moreover $\Pi f=0$, since $f=Wf/\xi$ lies in the range of $I-\Pi$. In particular $f$ is not constant, so $t\ge1$.

\paragraph{Replacing the pairs one at a time.}
Fix an input row $D$ and write $\zeta_j$ for the output of $AA^*$ at the two sites of the $j$th marked pair, so that $(AA^*f)(D)=\mathbb E\bar f(\zeta_1,\ldots,\zeta_t)$. Let $\nu_j$ be the conditional law of $\zeta_j$ given $\zeta_1,\ldots,\zeta_{j-1}$, and let $\mu_j$ be the product of the laws $Q_{U_i}$ at the two sites $i$ of the pair. When a site of pair $j$ is exposed, fewer than $2j$ sites have been exposed before it, so applying~\eqref{eq:onesite} to its two sites in turn gives $\|\nu_j-\mu_j\|_{\mathrm{TV}}\le16j/(\rho N)$ for every attainable value of the earlier pairs. Put $\nu_j=\mu_j$ at the other values.

For $0\le j\le t$ let $e_j$ be the expectation of $\bar f$ when the first $j$ pairs are drawn independently from $\mu_1,\ldots,\mu_j$ and the remaining pairs are then drawn in order from $\nu_{j+1},\ldots,\nu_t$. Thus $e_0=(AA^*f)(D)$, while $e_t$ is the expectation of $\bar f$ under the product law $\mu_1\otimes\cdots\otimes\mu_t$. This law depends on $D$ only through the classes at the marked sites, so $e_t=g(U)$ for a function $g$ of the class string. The numbers $e_{j-1}$ and $e_j$ differ only in the law of pair $j$ given the earlier pairs, which in both cases are independent draws from $\mu_1,\ldots,\mu_{j-1}$. If the two entries of an earlier pair agree, then $\bar f$ vanishes whatever follows, and by independence the earlier pairs all disagree with probability at most $(1-c)^{j-1}$. Hence $|e_{j-1}-e_j|\le2\|f\|_\infty(1-c)^{j-1}\,16j/(\rho N)$, and summing over $j$,
\begin{equation}
 \big|(AA^*f)(D)-g(U)\big|
 \le \frac{32\|f\|_\infty}{\rho N}\sum_{j=1}^tj(1-c)^{j-1}
 \le \frac{32}{\rho c^2N}\|f\|_\infty .
 \label{eq:stop}
\end{equation}
Since $\Pi f=0$ and $\Pi g=g$, the identity~\eqref{eq:ideal} gives $\xi f=Wf=(I-\Pi)(AA^*f-g)$. A conditional expectation does not increase the maximum norm, so~\eqref{eq:stop} gives $\xi\|f\|_\infty\le64\|f\|_\infty/(\rho c^2N)$. Hence $\|A-B\|_{L^2\to L^2}^2=\|W\|_{L^2\to L^2}=O(N^{-1})$, which proves Lemma~\ref{lem:basic}.

\subsection{Many Gain Values}\label{app:sample}

Write $\eta=\|A-B\|_{L^2\to L^2}$. Given any array of gain vectors taking $J$ distinct values, let $f_j$ be the indicator of value $j$ on the columns. The mean total variation distance of a sampled gain under the two laws is at most
\[
 \tfrac12\sum_{j=1}^{J}\|(A-B)f_j\|_{L^1}
 \le \tfrac{\eta}{2}\sum_{j=1}^{J}\sqrt{\mathbb E f_j}
 \le \tfrac12\sqrt J\,\eta.
\]
For an integer $L\ge1$, form $G_L$ by replacing each vertex of $G_{\mathrm{dense}}$ by $L$ copies. For each original arrow $v\to v'$, draw an arrow from every copy of $v$ to every copy of $v'$. The same bound holds when we sample a uniform copy of each chosen column. Then the indicators become conditional frequencies in $[0,1]$ summing to one, and $\mathbb E f_j^2\le\mathbb E f_j$. Hence $\delta\le\sqrt J\,\eta/2$ in~\eqref{eq:sample}, and with $\lambda=\sqrt{8\log(K)/m}$ that bound becomes
\begin{equation}
 \frac{R_K(G_L^{\mathrm{rev}})}{L n_{\mathrm{dense}}}\le
 \sqrt{\frac{\log K}{2m}}+\frac{m-1}{4}\sqrt J\,\eta
 \label{eq:samplefull}
\end{equation}
for that alphabet. In particular $G_1=G_{\mathrm{dense}}$. Use $J=2^K$ for the cube, or $J=2$ for the sign problem. Independent rounding of visible gains extends the strategy to the continuous cube using the very same observations. This argument does not require any concentration assumption on the adversary's gains.

\section{Making Both Directions Sparse}\label{app:sparse}

We prove Theorem~\ref{thm:rev} at the stated horizon. Work in the easy direction, with $m$ batches. The hard graph is its exact reverse. Sampling matchings serves two purposes. It replaces the dense graph by a list of vertices that fits the horizon, and on a long list no single vertex is a likely target of a sampled observation. This controls the probability of closing a short cycle, in the spirit of the deletion method of \citet{erdos} for graphs of large girth.

\subsection{Sampling the Vertices}\label{app:size}

Use $N=120\lceil m^2/120\rceil$ and $D_0=5m^2$. There are $M_0\le4^{2N}$ admissible letter strings and $Z\le 6^{2N}$ possible rows $(U,X)$. Write $a(d,v),b(d,v)$ for the densities of $A,B$ relative to the uniform column law. For every column $v$ their means over rows are one, so both densities lie in $[0,Z]$. The second is independent of the matching at fixed letters.

For each admissible letter string $Y$, sample $q=\lfloor n/(mM_0)\rfloor$ independent uniform matchings with replacement, independently across strings. Keep a distinct index for every draw, and use the same list in every batch. Each batch then has $V_0=M_0q$ indexed vertices, and the $m$ batches have $n'=mV_0\le n$ vertices in total. Since $V_0>n/m-M_0$ and both $\log M_0$ and $\log Z$ are $O(m^2)$, an absolute $C_0$ in Theorem~\ref{thm:rev} ensures, uniformly for $\kappa\ge3$ and all large $m$,
\begin{equation}
 V_0\ge\max\{2Z^6N^2,\ m^3ZD_0^\kappa\},\qquad q\ge m .
 \label{eq:listsize}
\end{equation}
Write $\widetilde A,\widetilde B$ for the operators using the original densities relative to the uniform law on the list. The operator $\widetilde B$ is still a Markov kernel that maps the uniform row law to the uniform law on the list, because $b$ ignores the matching and every string has equally many indices. Conditional on the latent string $U$ drawn at a uniform indexed vertex, that vertex has precisely this ideal law, since the letter marginal did not change and the draw of $U$ ignores the matching.

Put $r=\widetilde A\mathbf1$ and $\widetilde W=(\widetilde A-\widetilde B)(\widetilde A-\widetilde B)^*$. The kernel density of $\widetilde W$ at $d,d'$ is the mean over the list of $(a-b)(d,v)(a-b)(d',v)$, and $r(d)$ is the mean over the list of $a(d,v)$. Every string is sampled equally often, so their expectations are the corresponding density of $W$ and one. By independence their variances are at most $Z^4/V_0$ and $Z^2/V_0$. Summing over rows,
\[
 \mathbb E\Big[\sum_d\big(r(d)-1\big)^2
 +\sum_{d,d'}\big|\widetilde W(d,d')-W(d,d')\big|^2\Big]
 \le\frac{Z^3+Z^6}{V_0}\le N^{-2}.
\]
Fix a list for which the bracket is at most $N^{-2}$. Then $|r-1|\le1/N$ at every row. The Hilbert--Schmidt norm of $\widetilde W-W$ is the root mean square of its kernel density with these probability measures, so it is at most $1/N$. Since the operator norm is bounded by the Hilbert--Schmidt norm, Lemma~\ref{lem:basic} gives $\|\widetilde A-\widetilde B\|_{L^2\to L^2}=O(N^{-1/2})$.

\paragraph{Visible columns and unlikely targets.}
Divide $\widetilde A(d,\cdot)$ by $r(d)$ for every row $d$ to get a Markov kernel $\widehat A$. Every column that $\widehat A$ samples is visible to the current vertex. Since $\widetilde B$ is a contraction and $1/2\le r\le2$,
\[
 \|\widehat A-\widetilde B\|_{L^2\to L^2}
 \le 2\,\|\widetilde A-\widetilde B\|_{L^2\to L^2}+\|1/r-1\|_\infty=O(N^{-1/2}).
\]
The density of $\widehat A$ relative to the uniform law on the list is at most $2a$. Hence every column has mean density at most two over rows, which will control the load of a vertex, and
\begin{equation}
 \widehat A(d,v)\le 2Z/V_0\qquad\text{for every row $d$ and every indexed vertex $v$.}
 \label{eq:target}
\end{equation}
Distinct indices with coincident letters and matchings cause no issue, because every estimate above is stated per index.

\paragraph{Regret of one decision.}
The analysis of~\eqref{eq:sample} applies on the list with $\widehat A$ and $\widetilde B$ in place of $A$ and $B$. It uses only that the row drawn at a uniform listed vertex is uniform, which holds because every string has equally many indices, together with the exact conditional law of the current vertex and the uniform marginal of the ideal kernel. For sign gains $\delta\le\|\widehat A-\widetilde B\|_{L^2\to L^2}/2=O(1/m)$. With $\lambda=\sqrt{8\log 2/m}$, the strategy that samples its observations from $\widehat A$ therefore has normalized regret $O(m^{-1/2})$ on the $n'$ listed vertices.

\subsection{Fixing the Observations and Removing Short Cycles}\label{app:plans}

\paragraph{Fixing the plans.}
Independently at each of the $n'$ vertices sample $m$ plans. A plan draws $U$ conditional on the letters at that vertex. Given this row, it independently draws one indexed vertex from $\widehat A$ in every earlier batch and requests it. The action of a plan is the exponential-weights action on this sampled history. The learner selects one of its $m$ plans uniformly. Plans are part of the policy fixed before gains are given.

For a fixed sign array the $n'm$ plan rewards in $[0,1]$ are independent over the plan draws, even when plans request the same fixed sign. Their average has expectation at least the normalized benchmark minus $O(m^{-1/2})$ by the preceding calculation. Hoeffding's inequality gives
\[
 \Pr\{\text{some sign array loses more than }m^{-1/2}
               \text{ relative to its mean}\}\le 2^{n'}e^{-2n'} .
\]
The bound holds simultaneously over arrays, so the adversary may know the final graph.

\paragraph{Two acceptance tests.}
Reveal the rows of all plans, and then reveal the requests one at a time in a fixed order. Along the way build a simple undirected graph $\mathcal R$ on the $n'$ vertices of the $m$ batches, starting from the empty graph. When a plan at a vertex $x$ requests a vertex $y$, accept the request and add the edge $\{x,y\}$ to $\mathcal R$ if fewer than $4m^2$ requests for $y$ have been accepted so far (the load test) and $y$ lies outside the ball of radius $\kappa-1$ about $x$ in the current graph $\mathcal R$ (the distance test). Otherwise reject it. An accepted edge stays in $\mathcal R$ until the scan ends, even if another request of its plan is rejected later. A vertex issues at most $m(m-1)$ requests and has at most $4m^2$ requests for it accepted, so $\mathcal R$ has degree at most $D_0=5m^2$ at all times. Each new edge joins two vertices at distance at least $\kappa$, so it closes no cycle of length at most $\kappa$, and $\mathcal R$ has girth greater than $\kappa$ at all times. A request for an edge that is already present fails the distance test.

\paragraph{Few rejections.}
Fix a request from a vertex $x$. Given the rows and all earlier requests, its target is drawn from $\widehat A$ at the row of its plan, so by~\eqref{eq:target} it equals any given vertex with probability at most $2Z/V_0$. The ball in the distance test is determined by the earlier requests and contains at most $D_0^\kappa$ vertices. Hence the request fails the distance test with probability at most $2ZD_0^\kappa/V_0$.

For the load test, condition instead only on the target $y$ of this request. If the test fails, at least $4m^2$ requests of other plans hit $y$, accepted or not. A plan requests one vertex in each earlier batch, so each plan hits $y$ at most once, and the other plans are independent of one another and of the given request. For a fixed later batch and plan index, the sum over the requesting vertices of the probability of hitting $y$ is at most two. Indeed a uniform requesting vertex gives a uniform row, and each column's mean density under $\widehat A$ is at most two. The number of other plans hitting $y$ is therefore a sum of independent indicators with mean at most $2m(m-1)$, and a Chernoff bound shows that the load test fails with probability at most $e^{-c'm^2}$ for an absolute $c'>0$.

Discard every plan with a rejected request. A plan makes fewer than $m$ requests, so by~\eqref{eq:listsize} the expected fraction of discarded plans is at most $me^{-c'm^2}+2mZD_0^\kappa/V_0\le me^{-c'm^2}+2m^{-2}$. Markov's inequality bounds the chance that this fraction exceeds $m^{-1/2}$ by
$\sqrt m\,(m e^{-c'm^2}+2m^{-2})$.
Together with the payoff estimate this leaves a simultaneous successful realization for all large $m$. Replace discarded plans by uniform play, retaining their selection probabilities. The loss is at most $m^{-1/2}$ on every sign input. Keep only the edges requested by the remaining plans. All requests of these plans were accepted, so the edges form a subgraph of the final $\mathcal R$, which has degree at most $D_0$ and girth greater than $\kappa$. The batch order gives acyclicity. The selected plan uses at most $m-1$ observations. Independent rounding extends the guarantee to continuous inputs with the same observations.

\paragraph{Fitting the horizon.}
Isolate the remaining $n-n'<mM_0$ vertices. The benchmark is subadditive over disjoint sets of rounds and a round costs at most one, so their normalized cost in the easy direction is at most $mM_0/n\le1/q\le1/m$. In the hard direction use the same hidden site for all vertices in every batch. Every remaining observation still respects the observer's pairs. Give each isolated vertex the hidden side sign, contributing $1/2$ in expectation against this same comparator. Thus $R_2(G)\ge n/24$ at every stated horizon.

\section{Query Budgets}\label{app:queries}

This appendix proves the lower bounds for decisions that observe few rounds, used after Theorem~\ref{thm:rev} and in Section~\ref{sec:consequences}, and extends the sharp ratio to many experts.

\subsection{Lower Bound at Bounded Degree}\label{app:degree}

\paragraph{A testing bound.}
Let a hidden expert $H$ be uniform on $[K]$ and, given $H$, let the gain vectors of the rounds be independent with a common law. Consider a decision that queries at most $d$ other rounds, possibly adaptively. Its transcript can be generated from $d$ fresh gain vectors and independent randomness, by answering each query to a new round with the next fresh vector and repeating the stored answer for a round queried before. Let $\Lambda_h$ be the likelihood ratio of $d$ fresh gain vectors given $H=h$ against a reference law $Q$. For every guess $\widehat H$ computed from the transcript,
\begin{equation}
 \Pr(\widehat H=H)=\frac1K\sum_{h=1}^K\mathbb E_Q\big[\Lambda_h\mathbf1_{\{\widehat H=h\}}\big]
 \le\frac1K\,\mathbb E_Q\max_h\Lambda_h
 \le\frac1K\Big(\sum_{h=1}^K\mathbb E_Q\Lambda_h^2\Big)^{1/2},
 \label{eq:query}
\end{equation}
where the last step bounds the maximum by the root of the sum of squares and uses Jensen's inequality.

\paragraph{Two experts.}
Suppose the action at each vertex is a mixture of rules that each query at most $d$ other signs, with weights independent of the gains. Take $\delta=1/(4\sqrt{\max(1,d)})$ and a hidden fair sign $H$. Draw the signs independently given $H$ with conditional mean $\delta H$. Against fair signs one sign has likelihood ratio $1+\delta hs$ at the sign $s$, so $\mathbb E_Q\Lambda_h^2=(1+\delta^2)^d\le e^{1/16}$ for both values of $h$. By~\eqref{eq:query} a guess of $H$ from the queried signs is correct with probability at most $e^{1/32}/\sqrt2<3/4$, and so errs with probability at least $1/4$. The current sign is independent of the guess given $H$, so the comparison to playing $H$ costs at least $\delta/4$ per round. This bound survives mixing. The hindsight benchmark is at least as good as $H$ on every input. Thus every such strategy has worst-case expected regret at least $n\delta/4=n/(16\sqrt{\max(1,d)})$. If $|S_i|\le d$ for every $i$, this applies to every admissible strategy and gives the same lower bound on $R_2(G)$. Consequently, regret $O(n^{1-c})$ with $c>0$ requires $d$ of order at least $n^{2c}$.

In particular the maximum possible ratio of the two regrets for graphs of maximum undirected degree at most $\Delta$ is $O(\sqrt{\Delta+1})$. Taking $m=\lfloor\sqrt{\Delta/5}\rfloor$ in Theorem~\ref{thm:rev} gives a ratio of $\Omega(\Delta^{1/4})$ even for arbitrarily large prescribed finite girth. The easy policy itself is optimal up to constants among policies with its query budget $m-1$.

\subsection{Many Experts}\label{app:inspect}

In fact for integers $K\ge2$, $m$ large and prescribed finite girth, there are arbitrarily large acyclic graphs with
\begin{equation}
 \Delta\le 5m\lceil Km/\log K\rceil,\quad
 R_K(G)\ge n/24,\qquad
 R_K(G^{\mathrm{rev}})\lesssim n\min\{1,\sqrt{(\log K)/m}\}.
 \label{eq:moreinspect}
\end{equation}
The reverse policy uses at most $m-1$ observations and attains the best possible order for this query budget even among adaptive policies. Thus for \emph{every fixed} $K$ the sharp triangle-free reversal ratio is $\Theta_K(\Delta^{1/4})$. The upper bound on the ratio follows by copying experts in the two-expert lower bound.

To see~\eqref{eq:moreinspect}, use all matchings of the construction of Section~\ref{sec:construction} and choose $N$ large enough for the second term of~\eqref{eq:samplefull} with $J=2^K$ to be at most $1/\sqrt m$. Start from $G_L^{\mathrm{rev}}$ on $n=L n_{\mathrm{dense}}$ vertices and take $P_0=\lceil Km/\log K\rceil$ plans per copy, sampling from $A$ itself and requesting a uniform copy of each sampled column. A union bound over $2^{Kn}$ possible inputs now costs $\sqrt{(\log K)/m}$ since
$2^{Kn}\exp(-2nP_0(\log K)/m)\le e^{-nK}$.
Run the two acceptance tests of Appendix~\ref{app:plans} with the load threshold $4mP_0$, which gives degree at most $5mP_0$. The mean load is at most $mP_0$, so a request fails the load test with probability at most $e^{-c'mP_0}$. Given the sampled column, the copy index of the target is uniform among the $L$ copies, so a request fails the distance test with probability at most $(5mP_0)^\kappa/L$. Choose $L$ last so that a plan has a rejected request with probability at most $me^{-c'mP_0}+m^{-2}$, and apply Markov's inequality as above. The hard direction duplicates one expert. Uniform play gives the trivial bound for large $K$.

For the matching lower bound choose a hidden uniform expert $H$, and give all entries independent Bernoulli gains conditional on $H$. The means are $1/2$ except for expert $H$, with mean $1/2+\delta$ for
$\delta=\tfrac14\min\{1,\sqrt{(\log K)/m}\}$.
A decision makes at most $d=m-1$ queries. Against the product law with all means $1/2$, one gain vector has likelihood ratio $1\pm2\delta$ according to the gain of expert $h$, so $\mathbb E_Q\Lambda_h^2=(1+4\delta^2)^d\le e^{4m\delta^2}\le K^{1/4}$ for every $h$. By~\eqref{eq:query} a guess of $H$ is correct with probability at most $K^{-1}(K\cdot K^{1/4})^{1/2}=K^{-3/8}\le2^{-3/8}<4/5$, for every $K\ge2$. Each error costs $\delta$ relative to $H$ in expectation, so the regret is at least $n\delta/5$. All statements about queries count the entire information used at the decision, with no separate cache of earlier observations.

\section{Orthogonality, Orders and Independent Sets}\label{app:sep}

\subsection{A Gaussian Lower Bound}

\begin{lemma}[Orthonormal representations]\label{prop:ortho}
Let $G$ be a loopless graph and let $u_1,\ldots,u_n$ be unit vectors with $\langle u_i,u_j\rangle=0$ whenever $i$ and $j$ are adjacent in its underlying graph, that is, an orthonormal representation of the complement of this graph \citep{lovasz}. Then for every unit vector $h$,
\[
 R_2(G)\ge\frac1\pi\sum_i\arcsin|\langle u_i,h\rangle|
 \ge\frac1\pi\sum_i|\langle u_i,h\rangle| .
\]
In particular $R_2(G)\ge\sqrt V/\pi$, where
\begin{equation}
 V=\max\left\{\left\|\sum_i u_i\right\|^2:\ \|u_i\|=1,\quad
 \langle u_i,u_j\rangle=0\text{ on edges}\right\}.
 \label{eq:theta}
\end{equation}
\end{lemma}
\begin{proof}
Changing the sign of a vector preserves the hypotheses, so we may assume $\langle u_i,h\rangle\ge0$ for every $i$. Draw a standard Gaussian vector $Z$ in the span of $h$ and the vectors $u_i$, and take $\epsilon_i=\operatorname{sign}\langle Z,u_i\rangle$. Each sign has zero mean conditional on its view, since orthogonality to every visible vector implies independence of the entire visible Gaussian vector. Compare to $H=\operatorname{sign}\langle Z,h\rangle$. The angle between two vectors divided by $\pi$ is the probability of disagreement of their Gaussian signs, by rotation invariance in the plane they span. For unit vectors $u,v$ this is Grothendieck's identity \citep{alonnaor},
\begin{equation}
 \mathbb E\big[\operatorname{sign}\langle Z,u\rangle\operatorname{sign}\langle Z,v\rangle\big]=\frac2\pi\arcsin\langle u,v\rangle .
 \label{eq:gid}
\end{equation}
Hence
\[
 \mathbb E\left|\sum_i\epsilon_i\right|\ge\sum_i\mathbb E[H\epsilon_i]
 =\frac{2}{\pi}\sum_i\arcsin\langle u_i,h\rangle ,
\]
and~\eqref{eq:bayes} gives the first bound. The second holds because $\arcsin x\ge x$ on $[0,1]$. For the last claim take maximizing vectors and $h$ in the direction of $s=\sum_iu_i$, so that $\sum_i|\langle u_i,h\rangle|\ge\langle s,h\rangle=\sqrt V$.
\end{proof}

The parameter $V$ optimizes over correlation matrices with zeros on edges. It is the value of the semidefinite program for the Lov\'asz number $\vartheta$ of the underlying graph \citep{lovasz} when the trace constraint is replaced by a unit diagonal, which fixes the scale of every round. The last step of the proof gives $R_2(G)\ge(\mathbf1^\top M\mathbf1)^{1/2}/\pi$ for every feasible Gram matrix $M$. Since $M/n$ has trace one, $V\le n\vartheta$, so the bound $\sqrt V/\pi$ is at most $\sqrt{n\vartheta}/\pi$. The first bound of the lemma can be larger, but it never exceeds $\sqrt{n\vartheta}/2$, because $\arcsin x\le\pi x/2$ on $[0,1]$ and, after sign changes, $\sum_i|\langle u_i,h\rangle|\le\|\sum_iu_i\|\le\sqrt V$. On the empty graph, taking every $u_i$ equal to $h$ gives $n/2$ in the first bound and $n/\pi$ in the other two.

\subsection{The Two Programs}\label{app:programs}

Let $\mathcal C$ be the family of maximal orders and $\mathcal I$ the family of independent sets of the underlying undirected graph. We use the programs of \citet[Equations (3) and (12)]{gs}. The order program is
\[
 \mathrm{UB}(G)=
 \min_{\lambda\ge0}\ \sum_{C\in\mathcal C}
                  \left(\sum_{i\in C}\lambda_{C,i}^2\right)^{1/2},
 \qquad
 \sum_{C\ni i}\lambda_{C,i}=1\quad\text{for all }i .
\]
The independent-set program, written with our convention for $S_i$, is
\begin{equation}
 \mathrm{ILB}(G)=
 \sup_{w\in\mathbb R^{\mathcal I}}\ \sum_i\left(\sum_{I\ni i} w_I^2\right)^{1/2},
 \qquad
 \sum_{I:I\cap S_i\ne\varnothing} w_I^2\le1
       \quad\text{for all }i .
 \label{eq:ilb}
\end{equation}
The constraints in~\eqref{eq:ilb} can depend on the orientation.

On a graph with $n$ vertices in which orders have at most $r$ members, each order contributes at least $1/\sqrt r$ times the sum of its coefficients by Cauchy--Schwarz. Thus $\mathrm{UB}\ge n/\sqrt r$. The action of Algorithm~1 at a round is a gain-independent mixture with these coefficients of strategies observing only earlier members of the individual order. The lower bound of Appendix~\ref{app:degree} applies with $d=r-1$. In the triangle-free case one may take $\delta=1/2$ directly because a single observed sign then identifies the hidden sign with probability at most $3/4$. This proves the $n/8$ bound for the actual strategy, regardless of how the weights were chosen from the graph.

\paragraph{The conjecture as stated.}
In~\eqref{eq:ilb}, a vertex observed by nobody has an unconstrained singleton weight. Every nonempty finite acyclic graph has such a vertex, so the conjecture has content only on graphs with cycles. These are admitted by \citet[Section~1]{gs}, who let a round observe any set of other rounds.

A \emph{tournament} is a graph in which, of every two vertices, exactly one observes the other. Orient the pairs of $s\ge3$ vertices by independent fair coins and let $r=\lceil3\log_2s\rceil$. A given sequence of $r$ distinct vertices is an order with probability $2^{-r(r-1)/2}$, so the expected number of orders of length $r$ is at most $s^r2^{-r(r-1)/2}<1$, because $(r-1)/2>\log_2s$. Fix a tournament $T$ on $s$ vertices without such an order. Take disjoint copies $T_0,T_1,T_2$ of $T$ and let every vertex of $T_{j+1}$ observe every vertex of $T_j$, with indices modulo three. The result is a tournament $G_s$ on $N=3s$ vertices.

An order of $G_s$ cannot meet all three copies, since members $x_j\in T_j$ would have to appear with $x_0$ before $x_1$, $x_1$ before $x_2$ and $x_2$ before $x_0$. The members of an order in one copy form an order of $T$, so every order of $G_s$ has at most $2(r-1)$ members, and the Cauchy--Schwarz bound above gives $\mathrm{UB}(G_s)\ge N/\sqrt{2(r-1)}\ge N/\sqrt{2r}$. Any two vertices are adjacent, so the nonempty independent sets are the single vertices, and the objective of~\eqref{eq:ilb} is $\sum_i|w_{\{i\}}|$. Every vertex has at least $s$ observers, namely the vertices of the next copy, so its weight occurs in at least $s$ of the $N$ constraints. Summing the constraints therefore gives $s\sum_iw_{\{i\}}^2\le N$, and by the Cauchy--Schwarz inequality the objective is at most $N/\sqrt s=\sqrt{3N}$. Hence
\[
 \frac{\mathrm{UB}(G_s)}{\mathrm{ILB}(G_s)}\ge\sqrt{\frac{N}{6r}}
 =\Omega\Big(\sqrt{N/\log N}\Big).
\]
The argument uses only the two programs as stated in \citet{gs}. Since all nonempty independent sets are single vertices, the independent-set program on $G_s$ is their simpler lower bound program \citep[Equation~(11)]{gs}.

\section{Proofs of Proposition~\ref{prop:limit} and Inequality~(\ref{eq:stable})}\label{app:limit}

We turn an optimal law for $G$ in~\eqref{eq:bayes} into a Gaussian adversary for $G^{\mathrm{rev}}$.

\paragraph{A Gaussian comparison.}
We first extend Lemma~\ref{prop:ortho}. Let $F$ be a loopless graph and call the rounds in a set $I_0$ \emph{active}. Let $h$ and $u_i$, for $i\in I_0$, be unit vectors with $\langle u_i,h\rangle\ge0$, and for each active $i$ let $d_i$ be a unit vector orthogonal to $u_j$ for every active round $j$ that $i$ observes in $F$. Then
\begin{equation}
 \pi R_2(F)\ge\sum_{i\in I_0}\big(\arcsin|\langle u_i,d_i\rangle|-\arccos\langle u_i,h\rangle\big).
 \label{eq:gauss}
\end{equation}
To see this, let $Z$ be a standard Gaussian vector in the span of $h$ and all the vectors $u_i$ and $d_i$. Give each active round $i$ the sign $\epsilon_i=\operatorname{sign}\langle Z,u_i\rangle$, with gains $((1+\epsilon_i)/2,(1-\epsilon_i)/2)$, and give the other rounds zero gains. Compare with the expert $H=\operatorname{sign}\langle Z,h\rangle$, which the hindsight winner dominates. By Grothendieck's identity~\eqref{eq:gid}, the signs $H$ and $\epsilon_i$ differ with probability $\arccos\langle u_i,h\rangle/\pi$. Now fix an active round $i$ and let $Z^\perp$ be the projection of $Z$ orthogonal to $d_i$. The inactive rounds have constant gains, so everything that $i$ observes is a function of $Z^\perp$. Reveal all of $Z^\perp$ to round $i$. The remaining coordinate of $Z$ is an independent symmetric variable, so the best prediction of $\epsilon_i$ is the sign of $\langle Z^\perp,u_i\rangle$. This variable has correlation $(1-\langle u_i,d_i\rangle^2)^{1/2}$ with $\langle Z,u_i\rangle$, so by~\eqref{eq:gid} the prediction errs with probability $\pi^{-1}\arccos(1-\langle u_i,d_i\rangle^2)^{1/2}=\pi^{-1}\arcsin|\langle u_i,d_i\rangle|$, also when the projection of $u_i$ vanishes and this is $1/2$. The expected gain of an action is the probability that it predicts $\epsilon_i$, so the difference of the two error probabilities bounds the expected regret at round $i$ from below. Summing over the active rounds gives~\eqref{eq:gauss}. With all rounds active and $d_i=u_i$ this is Lemma~\ref{prop:ortho}.

\paragraph{The forward law.}
Take a law $\nu$ attaining the maximum in~\eqref{eq:bayes} for $G$, which exists by compactness. Work in $L^2(\nu)$, the real functions of the sign array, identified when they agree $\nu$-almost surely, with the inner product $\langle f,g\rangle=\mathbb E_\nu[fg]$. Write $f_i$ for the sign of round $i$ and $h$ for the sign of $\sum_if_i$, with $h=1$ where the sum vanishes, so that $h$ and every $f_i$ are unit vectors. Let $E_i$ be the conditional expectation given the view $f_{S_i}$ of round $i$, which is an orthogonal projection, and put $P_i=I-E_i$. Put $t_i=\langle h,f_i\rangle$, $\ell_i=\mathbb E|E_if_i|$ and $q_i=t_i-\ell_i$. Since $\sum_it_i=\mathbb E|\sum_if_i|$, the choice of $\nu$ gives
\begin{equation}
 \sum_i q_i=2R_2(G).
 \label{eq:qsum}
\end{equation}
A sign that round $i$ observes is a function of its view. Hence
\begin{equation}
 P_if_j=0\qquad\text{whenever $i$ observes $j$ in $G$.}
 \label{eq:blind}
\end{equation}
Moreover
\begin{equation}
 \|P_if_i\|^2\ge1-\ell_i,\qquad
 \|P_ih\|^2\ge\langle h,P_if_i\rangle\ge q_i .
 \label{eq:proj}
\end{equation}
Indeed $\|P_if_i\|^2=1-\mathbb E(E_if_i)^2$ and $(E_if_i)^2\le|E_if_i|$. Next $\langle h,P_if_i\rangle=t_i-\langle E_ih,E_if_i\rangle\ge t_i-\ell_i$, because $|E_ih|\le1$. Finally $\langle h,P_if_i\rangle=\langle P_ih,f_i\rangle\le\mathbb E|P_ih|$. Given the view, $h$ is a sign with conditional mean $\bar h=E_ih$, so $|h-\bar h|$ and $(h-\bar h)^2$ both have conditional mean $1-\bar h^2$, and $\mathbb E|P_ih|=\|P_ih\|^2$.

\paragraph{One direction for each round.}
Fix $\gamma>1$ and put
\[
 s=1-\gamma^{-2},\qquad b=\frac1{1+4s},\qquad a=1-b,\qquad
 z_i=P_i\big(af_i+bh\big),\qquad \Psi=I+(\gamma-1)\,hh^\top ,
\]
where $hh^\top$ denotes the orthogonal projection onto $h$. Then $\Psi$ is symmetric and $\Psi^{-1}=I-(1-\gamma^{-1})\,hh^\top$. At a fixed round drop the index and set
\[
 \alpha=\langle z,f\rangle,\qquad c=\langle h,z\rangle,\qquad w=\|z-ch\|,\qquad
 \beta=\|\Psi^{-1}f\|,\qquad r=\|\Psi z\| .
\]
Then $\beta^2=1-st^2\ge\gamma^{-2}$ and $r^2=\gamma^2c^2+w^2$. Since $z$ is the projection of $af+bh$, which has norm at most $a+b=1$, we have $\|z\|\le1$ and $\|z\|^2=\langle z,af+bh\rangle=a\alpha+bc$. By~\eqref{eq:proj}, $c=a\langle h,Pf\rangle+b\|Ph\|^2\ge q$ and
\[
 \|z\|^2=a^2\|Pf\|^2+2ab\langle h,Pf\rangle+b^2\|Ph\|^2
 \ge a^2(1-\ell)+(2ab+b^2)\,q=a^2(1-t)+q .
\]
Using $2a\beta w\le a^2\beta^2+w^2$ and $w^2=\|z\|^2-c^2$, we obtain
\begin{align}
 2a(\alpha-\beta w)&\ge 2a\alpha-a^2\beta^2-w^2
 =\|z\|^2-a^2\beta^2-b^2+(c-b)^2 \nonumber\\
 &\ge q-b^2-a^2\big(t-st^2\big) \nonumber\\
 &\ge q-b^2-\frac{a^2}{4s}=q-b .
 \label{eq:excess}
\end{align}
The third step maximizes $t-st^2$ over real $t$, and the last equality holds because $a=4sb$. Among the weights with $a+b=1$, this choice minimizes the threshold $b^2+a^2/(4s)$. Call a round \emph{active} if $q>b$. At an active round $c\ge q>0$, so $r\ge\gamma c>0$, and~\eqref{eq:excess} gives $\alpha>\beta w\ge0$. Moreover $\beta\le1$ and $r\le\gamma\|z\|\le\gamma$.

\paragraph{The reverse adversary.}
Apply~\eqref{eq:gauss} to $F=G^{\mathrm{rev}}$ with these active rounds, the same vector $h$, and
\[
 u_i=\Psi z_i/r_i,\qquad d_i=\Psi^{-1}f_i/\beta_i .
\]
These are unit vectors, and $\langle u_i,h\rangle=\gamma c_i/r_i>0$. An active round $j$ that $i$ observes in $G^{\mathrm{rev}}$ observes $i$ in $G$, so by~\eqref{eq:blind}
\[
 \langle\Psi z_j,\Psi^{-1}f_i\rangle=\langle z_j,f_i\rangle
 =\big\langle af_j+bh,\,P_jf_i\big\rangle=0 ,
\]
and $d_i$ is orthogonal to $u_j$ as required. Since $r_i^2=\gamma^2c_i^2+w_i^2$, we have $\arccos\langle u_i,h\rangle=\arcsin(w_i/r_i)$, while $\langle u_i,d_i\rangle=\alpha_i/(\beta_ir_i)$. Here $0\le w_i/r_i<\alpha_i/(\beta_ir_i)\le1$ by~\eqref{eq:excess} and the Cauchy--Schwarz inequality, and the derivative of $\arcsin$ is at least one. The term of round $i$ in~\eqref{eq:gauss} is thus at least
\[
 \arcsin\frac{\alpha_i}{\beta_ir_i}-\arcsin\frac{w_i}{r_i}
 \ge\frac{\alpha_i-\beta_iw_i}{\beta_ir_i}
 \ge\frac{q_i-b}{2a\gamma}.
\]
Summing over the active rounds and using~\eqref{eq:qsum},
\[
 \pi R_2(G^{\mathrm{rev}})\ge\frac{1}{2a\gamma}\sum_i(q_i-b)_+
 \ge\frac{2R_2(G)-nb}{2a\gamma},
\]
that is, $R_2(G)\le nb/2+\pi\gamma a\,R_2(G^{\mathrm{rev}})$. This is the inequality of the proposition, since $b=\gamma^2/(5\gamma^2-4)$ gives $b/2=1/10+2/(5(5\gamma^2-4))$ and $a=4(\gamma^2-1)/(5\gamma^2-4)$. For the last claim let $n\to\infty$ and then $\gamma\to\infty$.

\paragraph{Proof of~\eqref{eq:stable}.}
Now let $\nu$ be an arbitrary law of signs on $G$, and define $f_i$, $h$, $P_i$, $t_i$, $\ell_i$ and $q_i$ as above. The proofs of~\eqref{eq:blind} and~\eqref{eq:proj} did not use the optimality of $\nu$, and here $\sum_iq_i=2\rho_\nu$ and $\sum_i\ell_i=L_\nu$. Call a round active if $q_i>0$, so that $P_if_i\ne0$ by~\eqref{eq:proj}. Apply~\eqref{eq:gauss} to $F=G^{\mathrm{rev}}$ with these active rounds, the same vector $h$, and
\[
 u_i=P_if_i/\|P_if_i\|,\qquad d_i=f_i .
\]
An active round $j$ that $i$ observes in $G^{\mathrm{rev}}$ observes $i$ in $G$, so $\langle P_jf_j,f_i\rangle=\langle f_j,P_jf_i\rangle=0$ by~\eqref{eq:blind}, and $d_i$ is orthogonal to $u_j$ as required. At an active round, $\langle u_i,d_i\rangle=\|P_if_i\|\ge(1-\ell_i)^{1/2}$ because $P_i$ is a projection, and $\langle u_i,h\rangle\ge\langle h,P_if_i\rangle\ge q_i>0$ because $\|P_if_i\|\le1$, both by~\eqref{eq:proj}. Now $\arcsin(1-\ell)^{1/2}=\pi/2-\arcsin\ell^{1/2}$ and $\arccos q=\pi/2-\arcsin q$, and $x\le\arcsin x\le\pi x/2$ on $[0,1]$. The term of an active round $i$ in~\eqref{eq:gauss} is therefore at least
\[
 \arcsin q_i-\arcsin\sqrt{\ell_i}\ \ge\ q_i-\frac\pi2\sqrt{\ell_i} .
\]
The right-hand side is not positive at the other rounds. Summing over all rounds and using the Cauchy--Schwarz inequality,
\[
 \pi R_2(G^{\mathrm{rev}})\ge\sum_iq_i-\frac\pi2\sum_i\sqrt{\ell_i}
 \ge2\rho_\nu-\frac\pi2\sqrt{nL_\nu},
\]
which is~\eqref{eq:stable}.

\section{Random Acyclic Graphs and Identical Degree Sequences}\label{app:rates}

This appendix examines how far the number of observations determines the regret. We first prove a rate when the arrows are sampled independently, and then fix the in-degree and the out-degree of every round and exhibit three different rates.

\subsection{A Rate with Two Experts}

Fix the order $1,\ldots,n$ and independently include every possible arrow $s\to t$ with $s<t$ with probability $p$. This is the Erd\H{o}s--R\'enyi graph $G(n,p)$ with every edge directed from its earlier endpoint to its later one. The adversary knows the graph before it chooses the gains. Put $q=1-p$ and interpret the expression below as $n$ for $p=0$.

\begin{theorem}[Random acyclic graphs]\label{thm:public}
For any deterministic sequence $p=p_n\in[0,1]$, with probability at least $1-e^{-c n}$,
\[
 R_2(G)\asymp F(n,p)=
 \min\left\{n,\ \sqrt n+n^{3/4}(q/p)^{1/4}\right\}
\]
with absolute constants. The upper bound is achieved using $O(n+\sum_i|S_i|)$ arithmetic operations given $p$.
\end{theorem}

Let $O_{ts}=\mathbf1_{\{s\in S_t\}}$, $L_{ts}=\mathbf1_{\{s<t\}}$ and $E=O-pL$. Define
\[
 D=\max_{u,v\in\{-1,1\}^n}u^\top E v
   =\max_{v\in[-1,1]^n}\|Ev\|_{\ell^1} .
\]
The equality follows by optimizing each coordinate at an endpoint. Thus $D=\|E\|_{\ell^\infty\to\ell^1}$, which is within a factor four of the cut norm of $E$ \citep{alonnaor}. For fixed $u,v$, the sum consists of independent centered terms of absolute value at most one and total variance at most $n^2pq/2$. With $d=8n(1+\sqrt{npq})$, Bernstein's inequality gives
\[
 \Pr(D>d)\le 4^n\exp\left(-\frac{d^2}{n^2pq+2d/3}\right)\le e^{-n}.
\]
This uniform event is used for both bounds. The algorithm need not compute $D$.

\paragraph{A deterministic estimate.}
Both bounds of Theorem~\ref{thm:public} come from one estimate in terms of $D$. For every graph in which each round observes only earlier rounds, every $p\in(0,1]$ and every fixed $K\ge2$,
\begin{equation}
 \sqrt n+n\sqrt{\frac{q}{1+D/n}}\ \lesssim\ R_2(G)\ \le\ R_K(G)
 \ \lesssim_K\ \min\Big\{n,\ \sqrt{n+D/p}\Big\}.
 \label{eq:matrixbound}
\end{equation}
The middle inequality holds because the additional experts can copy the second one. We prove the outer estimates next. The explicit graphs below and in Appendix~\ref{app:triangle} use them as well.

\paragraph{Upper bound on a fixed graph.}
Center the gains as $x_t=g_t-\frac12\mathbf1$, which does not change the regret, and let $F_\lambda(z)=\max_a\{\langle z,a\rangle-\lambda\|a\|_2^2/2\}$ for $z\in\mathbb R^K$, with the maximum over the simplex. Let $P$ denote Euclidean projection onto the simplex. Then $\nabla F_\lambda(z)=P(z/\lambda)$ is $1/\lambda$-Lipschitz in the Euclidean norm. Moreover $F_\lambda(0)=-\lambda/(2K)$ and $F_\lambda(z)\ge\max_jz_j-\lambda/2$. For $p>0$ play $\nabla F_\lambda((Ox)_t/p)$ at round $t$. To compare with full history, telescope $F_\lambda$ along the true prefix sums $(Lx)_t$ with increments $x_t$, where $\|x_t\|_2^2\le K/4$. The resulting bound on the regret of the full-history gradients $\nabla F_\lambda((Lx)_t)$ is $\lambda(1-1/K)/2+nK/(8\lambda)$. The projection $P$ is continuous and piecewise affine. On each open region where the support of $P(z)$ is fixed and has size $k$, the Jacobian of $P$ is $I-\mathbf1\mathbf1^\top/k$ on that support and zero elsewhere. Its induced $\ell^1$-norm is $2(1-1/k)\le 2(1-1/K)$. By continuity the resulting Lipschitz bound holds on the closure of each region. Subdividing any line segment into pieces lying in these closures gives the same bound globally, so $\nabla F_\lambda$ is $2(1-1/K)/\lambda$-Lipschitz in the $\ell^1$-norm. Since $\|x_t\|_\infty\le1/2$ and $\sum_t\|(Ex)_t\|_{\ell^1}=\sum_j\|Ex_{\cdot j}\|_{\ell^1}\le KD/2$, replacing the full-history gradients by the actual actions costs at most $(K-1)D/(2p\lambda)$, even for graph-dependent gains. Hence
\begin{equation}
 R_K\le\frac{\lambda}{2}\Big(1-\frac1K\Big)+\frac{nK}{8\lambda}+\frac{(K-1)D}{2p\lambda}.
 \label{eq:graphupper}
\end{equation}
With $\lambda=\sqrt{n+D/p}$ and the trivial bound $R_K\le n$, this is the upper estimate in~\eqref{eq:matrixbound}. For two experts the action is $a_t=\operatorname{clip}((Oy)_t/(p\lambda))$ in the notation of~\eqref{eq:scalar}, truncating to $[-1,1]$, and~\eqref{eq:graphupper} becomes $R_2\le\lambda/4+n/(4\lambda)+D/(2p\lambda)$. For Theorem~\ref{thm:public}, work on the event $D\le d$, take $\lambda=\sqrt{n+2d/p}$ and use the trivial bound when $np<1$. For $p\le1/2$ and $np\ge1$, $n/p\le\sqrt2\,n^{3/2}\sqrt{q/p}$. For $p>1/2$ one has $n/p\le2n$. This proves the required upper bound. Each action uses just the sum of the observed differences.

\paragraph{Diagonal correction.}
Let $J$ be the all-ones matrix and let $A=J-I-O-O^\top$ be the adjacency matrix of the missing unordered pairs. Set $B=A-q(J-I)=-E-E^\top$. We claim
\begin{equation}
 \min_{\operatorname{diag}(b)+B\succeq0}\sum_i b_i
 =\max_{X\succeq0,\ X_{ii}=1}-\langle B,X\rangle
 \le 2K_{\mathrm G}D ,
 \label{eq:diag}
\end{equation}
where $K_{\mathrm G}<1.79$ is Grothendieck's constant \citep{krivine}. The equality is semidefinite duality, with a large constant diagonal and $X=I$ providing strict feasibility. The inequality is Grothendieck's inequality \citep{alonnaor}. Indeed, write $X$ as the Gram matrix of unit vectors $\xi_1,\ldots,\xi_n$. Then $-\langle B,X\rangle=2\sum_{t,s}E_{ts}\langle\xi_t,\xi_s\rangle\le2K_{\mathrm G}\|E\|_{\ell^\infty\to\ell^1}=2K_{\mathrm G}D$.

\paragraph{Lower bound.}
Take an optimal $b$ in~\eqref{eq:diag}. Its entries are nonnegative by the diagonal constraint. Put $\Sigma=\operatorname{diag}(1+b_i)$ and
\[
 M=\Sigma^{-1/2}(\Sigma+A)\Sigma^{-1/2},\qquad
 \Sigma+A=\operatorname{diag}(b)+B+pI+qJ\succeq qJ .
\]
The matrix $M$ has unit diagonal, vanishes on the observed pairs and is positive semidefinite, so it is feasible in~\eqref{eq:theta}. Its entries are nonnegative, which gives the first bound below. The comparison with $qJ$ and Jensen's inequality give the second:
\[
 \mathbf1^\top M\mathbf1\ge
 \max\Big\{n,\ q\Big(\sum_i(1+b_i)^{-1/2}\Big)^2\Big\}
 \ge\max\Big\{n,\ \frac{qn^2}{1+n^{-1}\sum_ib_i}\Big\}.
\]
Since $\sum_ib_i\le2K_{\mathrm G}D$ by~\eqref{eq:diag} and $R_2^2\ge\mathbf1^\top M\mathbf1/\pi^2$ by Lemma~\ref{prop:ortho}, this is the lower estimate in~\eqref{eq:matrixbound}. On $D\le d$ we have $d/n=8(1+\sqrt{npq})$. Consequently
\[
 R_2^2\ge \frac{\mathbf1^\top M\mathbf1}{\pi^2}
       \ \gtrsim\ n+\frac{n^2 q}{1+\sqrt{npq}} .
\]
If $npq\ge1$ the second term has order $n^{3/2}\sqrt{q/p}$. If $npq<1$ and $p\le1/2$, it has order $n^2$. If $npq<1$ and $p>1/2$, $nq<2$ and the first term suffices. This finishes Theorem~\ref{thm:public}.

\subsection{A Change of Rate with Identical Degree Sequences}

For $n=2r$, where $r$ is a power of two, there are explicit acyclic examples in which round $t$ has in-degree exactly $\lfloor(t-1)/2\rfloor$ and round $s$ has out-degree exactly $\lfloor(n-s)/2\rfloor$ in all three cases, but with rates
\[
 \Theta(\sqrt n),\qquad\Theta(n^{3/4}),\qquad\Theta(n).
\]
Group consecutive rounds in pairs. Between each earlier pair and later pair put a perfect matching, with a plus sign denoting equal parities and a minus sign opposite parities. Put no edges within pairs. This ensures the counts. All plus signs give two full-history subsequences. All minus signs permit one common hidden sign at every odd round, with even rounds set to constant gains. These give the first and last rates, using Lemma~\ref{prop:ortho} with orthonormal vectors for the universal lower bound $\sqrt n/\pi$.

For the middle example use the signs below the diagonal of $T_r$, defined by
\[
 T_1=(0),\quad T_{2a}=\begin{pmatrix}T_a&0\\H_a&T_a\end{pmatrix},
 \qquad H_1=(1),\quad H_{2a}=\begin{pmatrix}H_a&H_a\\H_a&-H_a\end{pmatrix}.
\]
The identity $H_aH_a^\top=aI$ implies
$\|T_{2a}\|_{\mathrm{op}}\le\|T_a\|_{\mathrm{op}}+\sqrt a$,
so $\|T_r\|_{\mathrm{op}}=O(\sqrt r)$. At $p=1/2$ the error matrix is
\[
 E=T_r\otimes(ww^\top/2)-I_r\otimes
           \begin{pmatrix}0&0\\1/2&0\end{pmatrix},\qquad w=(1,-1)^\top .
\]
It has operator norm $O(\sqrt n)$ and $D=O(n^{3/2})$. The estimate~\eqref{eq:matrixbound} with $p=1/2$ now gives the middle rate.

\section{The Best Triangle-Free Graph}\label{app:triangle}

The degree result in Section~\ref{sec:ratio} concerns how much \emph{reversal} can cost when the number of vertices is unrestricted. A related design problem fixes the horizon and asks for the smallest achievable regret when no three rounds may be pairwise linked but the graph is otherwise free.

\begin{theorem}[Triangle-free graphs]\label{thm:triangle}
For $n\ge1$ and $\Delta\ge1$ the minimum of $R_2(G)$ over all $n$-vertex graphs of triangle-free underlying graph and maximum degree at most $\Delta$ satisfies
\begin{equation}
 \min_G R_2(G)\asymp
    \max\{n^{5/6},\,n/\Delta^{1/4}\}.
 \label{eq:triangle}
\end{equation}
The minimum over acyclic graphs has the same order. There is an explicit construction for which both directions attain that order. The same conclusions hold for each fixed $K$ with constants depending on $K$.
\end{theorem}

This determines the largest possible approximation ratio of a fixed mixture of order strategies on triangle-free graphs up to constants. Every such strategy has worst-case regret between $n/8$ and $n$ for two experts. Its largest ratio to optimal play at fixed $n$ and unrestricted degree is therefore $\Theta(n^{1/6})$. For reversal, the same bounds limit the ratio $R_2(G)/R_2(G^{\mathrm{rev}})$ on triangle-free graphs to $O(n^{1/6})$ at fixed $n$, since both directions have regret $\Omega(n^{5/6})$ and at most $n/2$.

\subsection{Lower Bound and Its Graph-Theoretic Origin}

The degree argument in Section~\ref{sec:ratio} is an explicit orthonormal representation of the complement. Related bounds on the theta function of complements occur in \citet[Lemma 3.3]{balla}, and the extremal theta behavior at fixed $n$ is classical \citep{alonramsey}. The same representation gives the bound at fixed $n$ when it is projected onto a different direction. Write $d_i$ for the degree of vertex $i$, take the vectors $v_i$ of Section~\ref{sec:ratio} with $\theta=n^{-1/3}$, and put
\[
 h_0=\frac{1+3\theta}{\sqrt{2\theta}}\,e_0-\theta\sum_{j=1}^n e_j .
\]
Then $\langle v_i,h_0\rangle=1+2\theta+\theta^2d_i=\|v_i\|^2$ for every $i$, while $\|h_0\|^2=(1+3\theta)^2/(2\theta)+n\theta^2\le9/\theta$. Since $\|v_i\|\ge1$, each unit vector $v_i/\|v_i\|$ has projection at least $\sqrt\theta/3$ onto $h_0/\|h_0\|$. Lemma~\ref{prop:ortho} gives $R_2(G)\ge n^{5/6}/(3\pi)$ whenever the underlying graph is triangle-free. Together with the bound $R_2\ge n/(\sqrt2\,\pi(1+\Delta)^{1/4})$ of Section~\ref{sec:ratio}, this is the lower bound in~\eqref{eq:triangle}. Extra experts can copy an existing expert, preserving the lower bound.

\subsection{The Upper Bound}

Triangle-free regular graphs on $n_0$ vertices with degree of order $n_0^{2/3}$ and all nonprincipal eigenvalues bounded in absolute value by $O(n_0^{1/3})$ were first constructed by \citet[Theorem 2.1]{alonramsey}. The regret depends on more than this spectrum, because the error matrix $E$ of Appendix~\ref{app:rates} keeps only the entries below the diagonal in the order of the rounds, and a fixed triangular truncation can enlarge the cut norm of a matrix by an unbounded factor \citep{mishura}. We use a variant of the simplified Cayley graph in the lecture notes of \citet[Section~2]{kopparty}, with the generators changed so that their first coordinate is one of the two parameters. Ordering the vertices in blocks by this coordinate lets us estimate the truncated matrix directly.

\paragraph{The graph.}
Let $\mu=2^k$ with $k\ge1$, let $\mathbb F$ be the field with $\mu$ elements, and fix a nonzero $\mathbb F_2$-linear map $\psi\colon\mathbb F\to\mathbb F_2$, for instance the trace. The vertices are the $n_0=\mu^3$ points of $\mathbb F^3$, and two vertices are adjacent when their difference lies in
\begin{equation}
 \Gamma=\big\{(a,\,ar,\,a^3r):\ a\in\mathbb F\setminus\{0\},\ r\in\mathbb F,\ \psi(r)=1\big\}.
 \label{eq:cayley}
\end{equation}
Sums and differences coincide in characteristic two, so adjacency is symmetric. Exactly $\mu/2$ elements $r$ have $\psi(r)=1$, and the first two coordinates of a point of $\Gamma$ determine $(a,r)$, so the graph is regular of degree $\mu(\mu-1)/2$.

The graph is triangle-free. A triangle would give points $(a,ar,a^3r)$ and $(b,br',b^3r')$ of $\Gamma$ whose sum is again in $\Gamma$, say equal to $(c,cr'',c^3r'')$ with $c=a+b\ne0$ and $\psi(r'')=1$. Every point $(x,y,z)$ of $\Gamma$ satisfies $z=x^2y$. For the sum this reads $a^3r+b^3r'=(a^2+b^2)(ar+br')$, that is, $ab(ar'+br)=0$, so $r'=br/a$. The second coordinate then gives $cr''=ar+br'=(r/a)(a^2+b^2)=(r/a)c^2$. Hence $r''=(r/a)(a+b)=r+r'$ and $\psi(r'')=\psi(r)+\psi(r')=0$, a contradiction.

\paragraph{The order.}
Call the $\mu^2$ vertices with a given first coordinate a \emph{block}. No edge joins two vertices of a block, since $a\ne0$ in~\eqref{eq:cayley}. Order the blocks arbitrarily, order the vertices inside each block arbitrarily, and let every vertex observe its earlier neighbors. The resulting graph is acyclic, and its reverse is the same construction with the opposite order. Take $p=1/(2\mu)$ and $E=O-pL$ as in Appendix~\ref{app:rates}. We claim that, for every such order,
\begin{equation}
 \|E\|_{\mathrm{op}}\le\tfrac52\,\mu .
 \label{eq:blocknorm}
\end{equation}
Inside a block, $E$ agrees with $-pL$, which has fewer than $\mu^4$ nonzero entries there, all equal to $-p$. Its Frobenius norm on a block is thus at most $p\mu^2=\mu/2$, and the part of $E$ inside the blocks, a direct sum over the blocks, has operator norm at most $\mu/2$. It remains to bound the part $E'$ of $E$ between different blocks by $2\mu$.

Identify each block with $\mathbb F^2$ by the last two coordinates. For $\beta,\gamma\in\mathbb F$ let $\chi_{\beta,\gamma}(y,z)=(-1)^{\psi(\beta y+\gamma z)}$. If $c\ne0$ then $r\mapsto\psi(cr)$ is a nonzero linear map, so $\sum_r(-1)^{\psi(cr)}=0$. Since $\chi_{\beta,\gamma}\chi_{\beta',\gamma'}=\chi_{\beta+\beta',\gamma+\gamma'}$, the $\mu^2$ functions $\chi_{\beta,\gamma}$ are pairwise orthogonal, and they form a basis of the functions on a block.

Consider a block with first coordinate $x$ and an earlier block with first coordinate $x'$, and put $a=x+x'$. The corresponding block of $O$ maps a function $f$ on the earlier block to the function $(y,z)\mapsto\sum_{r:\psi(r)=1}f(y+ar,z+a^3r)$ on the later one. It therefore multiplies $\chi_{\beta,\gamma}$ by
\begin{equation}
 \sum_{r:\psi(r)=1}(-1)^{\psi((\beta a+\gamma a^3)r)}
 =\frac\mu2\Big(\mathbf1_{\{\beta a+\gamma a^3=0\}}-\mathbf1_{\{\beta a+\gamma a^3=1\}}\Big),
 \label{eq:charsum}
\end{equation}
as one sees by writing $\mathbf1_{\{\psi(r)=1\}}=(1-(-1)^{\psi(r)})/2$ and summing over all $r$. The corresponding block of $pL$ is $p$ times the all-ones matrix. It multiplies the constant function $\chi_{0,0}$ by $p\mu^2=\mu/2$ and annihilates every other $\chi_{\beta,\gamma}$. Hence this block of $E$ multiplies $\chi_{\beta,\gamma}$ by a scalar $\omega_{\beta,\gamma}(a)$, where $\omega_{0,0}=0$ and, for $(\beta,\gamma)\ne(0,0)$, $\omega_{\beta,\gamma}(a)$ is the right-hand side of~\eqref{eq:charsum}.

For $(\beta,\gamma)\ne(0,0)$ at most four nonzero $a$ have $\omega_{\beta,\gamma}(a)\ne0$. Indeed, $\beta a+\gamma a^3=0$ with $a\ne0$ means $\gamma a^2=\beta$, which has at most one solution because squaring is injective on $\mathbb F$, and $\gamma a^3+\beta a+1=0$ is a nonzero polynomial equation of degree at most three.

Let $\mathcal V_{\beta,\gamma}$ be the space of functions on the vertices whose restriction to every block is a multiple of $\chi_{\beta,\gamma}$. These $\mu^2$ spaces are mutually orthogonal, they span all functions, and $E'$ maps each of them to itself. In the orthonormal basis of $\mathcal V_{\beta,\gamma}$ formed by the functions $\chi_{\beta,\gamma}/\mu$ on the single blocks, $E'$ acts as the $\mu\times\mu$ matrix with entry $\omega_{\beta,\gamma}(x+x')$ when the block of $x'$ precedes the block of $x$ and zero otherwise. Each row and each column of this matrix has at most four nonzero entries, of absolute value at most $\mu/2$. The operator norm of a matrix is at most the geometric mean of its largest absolute row sum and its largest absolute column sum, which here is at most $2\mu$. Thus $\|E'\|_{\mathrm{op}}\le2\mu$, which proves~\eqref{eq:blocknorm}. The order enters only by deleting entries of these small matrices.

\paragraph{The regret.}
For sign vectors $u,v$ we have $u^\top Ev\le\|u\|_2\|E\|_{\mathrm{op}}\|v\|_2$, so~\eqref{eq:blocknorm} gives $D\le n_0\|E\|_{\mathrm{op}}\le\tfrac52n_0\mu$ and $D/p\le5n_0\mu^2$. Since $n_0=\mu^3$, the upper estimate in~\eqref{eq:matrixbound} gives $R_K\lesssim_K\sqrt{n_0+D/p}\lesssim n_0/\sqrt\mu$ for each fixed $K$, for every block order and hence in both directions. For two experts this is the clipped strategy of~\eqref{eq:graphupper} with $\lambda\asymp n_0/\sqrt\mu$.

If $\min\{n^{1/3},\sqrt{\Delta}\}<2$, the right-hand side of~\eqref{eq:triangle} is at least $n/\sqrt2$ and uniform play suffices. Otherwise let $\mu$ be the largest power of two that is at most this minimum, so that $n_0\le n$ and the degree is at most $\Delta$. Use $\lceil n/n_0\rceil$ disjoint copies and restrict to exactly $n$ vertices. Restriction cannot increase regret because removed vertices can be simulated with constant zero gains. Competing with separate comparators on the copies only raises the benchmark. Since $\lceil n/n_0\rceil n_0\le2n$, this proves~\eqref{eq:triangle} in both directions.

\end{document}